\documentclass[letterpaper]{article}
\usepackage{aaai2027}  

\usepackage[hyphens]{url}  
\usepackage{graphicx} 
\usepackage{natbib}  
\usepackage{caption} 
\usepackage{algorithm}
\usepackage{amsmath}
\usepackage{amssymb}
\usepackage{booktabs}
\usepackage{subcaption}
\usepackage{multirow}
\usepackage{algpseudocode}

\usepackage{helvet}  
\usepackage{courier}  
\usepackage[hyphens]{url}  
\usepackage{graphicx} 
\usepackage{natbib}  
\usepackage{caption} 
\newcommand{\ourmethod}{\textsc{Safe-GAD}\xspace}
\usepackage{xspace} 
\usepackage{amsfonts}

\usepackage{newfloat}
\usepackage{listings}
\usepackage{pifont}
\DeclareCaptionStyle{ruled}{labelfont=normalfont,labelsep=colon,strut=off} 
\floatstyle{ruled}
\newfloat{listing}{tb}{lst}{}
\floatname{listing}{Listing}

\usepackage{booktabs}

\title{\ourmethod: Camouflage-Aware Graph Anomaly Detection with Spatial-Spectral Representation Learning and Frequency-Gated Scoring}
\author{
    Enguang Zuo\textsuperscript{\rm 1}\equalcontrib,
    Lei Song\textsuperscript{\rm 2}\equalcontrib,
    Yue Tan\textsuperscript{\rm 4},
    Cheng Chen\textsuperscript{\rm 3},
    Chen Chen\textsuperscript{\rm 3}\corresponding,
    Yixin Liu\textsuperscript{\rm 4}\corresponding
}
\affiliations{
    \textsuperscript{\rm 1}School of Intelligence Science and Technology, Xinjiang University, Urumqi, China\\

    \textsuperscript{\rm 2}School of Computer Science and Technology, Xinjiang University, Urumqi, China\\

    \textsuperscript{\rm 3}School of Software, Xinjiang University, Urumqi, China\\
    \textsuperscript{\rm 4}School of Information and Communication Technology, Griffith University, Brisbane, Australia\\
    \{zeg, xjuchenchen\}@xju.edu.cn, songlei@stu.xju.edu.cn, \{yue.tan, yixin.liu\}@griffith.edu.au, chenchengoptics@gmail.com

}

\begin{document}

\maketitle

\begin{abstract}

Graph Anomaly Detection (GAD) plays an important role in various domains, such as e-commerce, social media security, and financial fraud detection. 
However, existing GAD methods are often misled by the camouflage behavior whereby anomalous nodes establish connections with similar benign entities to blend into normal communities. 
Such behavior can bias representation learning by smoothing anomalous nodes toward normal ones, making anomaly scoring less discriminative and unreliable. 
To address this issue, we propose a \textbf{S}patial-spectral \textbf{A}nd \textbf{F}requency-gated l\textbf{E}arning framework for camouflage-aware \textbf{G}raph \textbf{A}nomaly \textbf{D}etection (\ourmethod) to learn camouflage-resistant node representations and derive reliable anomaly scores. 
Specifically, to learn camouflage-resistant node representations, \ourmethod introduces a spatial-spectral debiased representation learning module to capture both community semantics and local heterogeneity, together with well-crafted loss functions to provide fine-grained supervision. 
Furthermore, to increase the reliability of anomaly scoring, a discrepancy-aware frequency-gated scoring module is developed to adaptively fuse low- and high-frequency signals.
Experiments on multiple datasets show the superior performance of \ourmethod in terms of effectiveness, efficiency, and robustness.

\end{abstract}

\section{Introduction}

Graph Anomaly Detection (GAD) \citep{ma2021comprehensive,qiao2025deep,liu2026few,liu2026rethinking} aims to identify a small number of anomalous nodes that deviate from normal patterns within graphs. GAD holds significant practical value in various real-world scenarios, such as financial fraud detection, social media security, e-commerce fake review detection, and cyber risk early warning. In recent years, Graph Neural Networks (GNNs) \citep{corso2024graph,wu2020comprehensive,zhou2020graph} have become a key technological foundation for GAD due to their ability to learn expressive node representations, node attributes, and topological dependencies. Built upon GNNs, some existing GAD methods design anomaly-oriented network architectures to learn more discriminative node representations from structural and attribute patterns \citep{liu2020alleviating,liu2021anomaly}. Meanwhile, many studies also explore different semi-supervised and self-supervised learning strategies to improve anomaly scoring, alleviating the dependence on abundant labels in scarce-label or even unsupervised scenarios \citep{jin2021anemone}. 

\begin{figure}[t]
    \centering
    \includegraphics[width=\columnwidth]{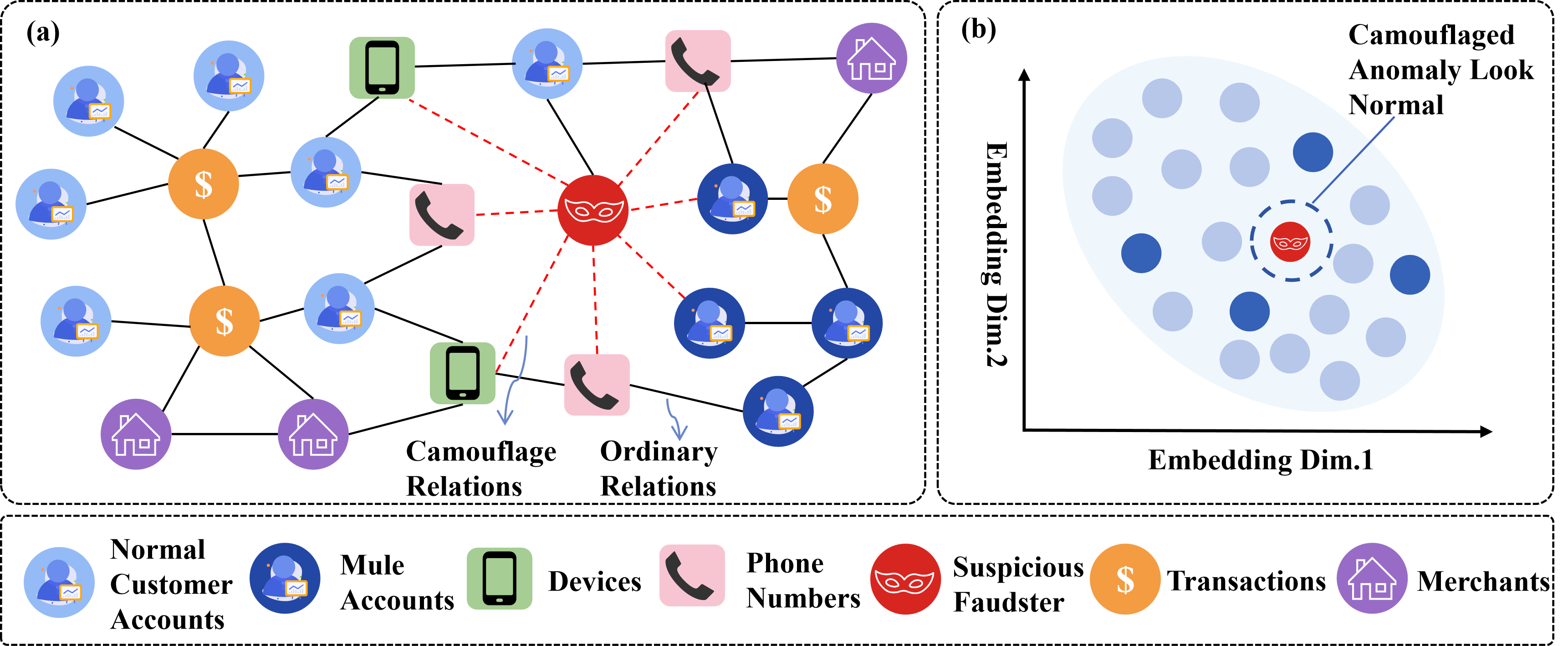} 
    \caption{Illustration of how camouflaged anomalous nodes interfere with detection capabilities of GNNs.}
    \label{fig:1}
\end{figure}

Although existing GAD techniques have achieved substantial progress, real-world anomalous nodes (e.g., fraudsters and spammers) are also evolving with \textbf{camouflage behaviors}, manipulating their local connectivity patterns and blending into normal communities to evade detection~\cite{dou2020enhancing,pan2026camera}. Figure~\ref{fig:1}a illustrates an example of such camouflage behavior in a financial transaction network, where suspicious fraudsters connect to benign entities through camouflage relations, making their local neighborhoods resemble those of normal accounts. The camouflage behaviors, in practice, can significantly hinder the effectiveness of most GAD methods. On the one hand, connections to feature-similar normal nodes can mislead the message-passing process of GNNs, causing anomalous \textit{representations} to be smoothed toward normal communities and hence hard to distinguish (see Figure~\ref{fig:1}b). On the other hand, biased representations can directly result in unreliable \textit{anomaly scoring}; more severely, camouflage behaviors may also invalidate mainstream scoring objectives. For example, affinity-based scoring often depends on ego-neighbor discrepancies~\cite{qiao2023truncated,liu2024arc}, which can be obscured by feature-similar camouflage connections.

While several advanced GAD studies have recognized the impact of camouflaged anomalies \citep{li2022devil}, they still lack a systematic camouflage-resistant framework for both representation learning and anomaly scoring under such scenarios. Against this background, we identify the following two critical challenges for camouflage-aware GAD that remain insufficiently addressed by existing methods. \textit{\textbf{Challenge 1}: How can we learn camouflage-resistant node representations under camouflage-induced structural bias?} 
Camouflaged anomalies introduce \textit{structural bias} by connecting to feature-similar normal nodes, which turn local topology into misleading evidence for normality.
Such bias injects false homophily into the observed graph and misleads message passing, while existing GAD methods often learn from this biased topology without explicit correction and frequency-domain disentanglement. However, since benign nodes also naturally form homophilous links, high feature similarity serves as a practical proxy for potentially misleading connections. Therefore, an ideal solution should suppress camouflage-prone links from the spatial structure while preserving anomaly-sensitive signals through frequency-aware representation learning.

Once we obtain camouflage-resistant representations, a follow-up question is: \textit{\textbf{Challenge 2}: How can we derive reliable anomaly scores without diluting camouflage-revealing discrepancies?} With frequency-aware representation learning, representations from low- and high-frequency views can capture distinct evidence for camouflaged anomaly detection. However, camouflaged anomalies may appear normal in the low-frequency view but remain suspicious in the high-frequency view, making their cross-frequency discrepancy especially important for scoring. Therefore, a desirable scoring mechanism should explicitly preserve such discrepancy and adaptively balance different frequency evidence to produce reliable anomaly scores.

To address the aforementioned challenges, this paper proposes a \textbf{S}patial-spectral \textbf{A}nd \textbf{F}requency-gated l\textbf{E}arning framework for camouflage-aware \textbf{G}raph \textbf{A}nomaly \textbf{D}etection, abbreviated as \ourmethod. To address \textit{\textbf{Challenge 1}}, we propose a \textbf{spatial-spectral debiased representation learning} module that produces camouflage-resistant node representations with both spatial intervention and spectral encoding. Specifically, we introduce a dual-frequency spectral encoding module to capture information from different frequency views, with spatial debiasing regularization imposed by a camouflage-suppression mechanism to suppress misleading neighborhood connections. To provide fine-grained supervision for representation learning, specialized and complementary loss functions are crafted. Moreover, to handle \textbf{\textit{Challenge 2}}, we introduce a \textbf{discrepancy-aware frequency-gated anomaly scoring} module to adaptively fuse the representations into final anomaly scores. This gated scoring module explicitly models cross-frequency discrepancy as gating evidence, ensuring that low- and high-frequency signals are dynamically fused for anomaly discrimination. Extensive experiments on nine datasets demonstrate that \ourmethod consistently improves \textbf{\textit{effectiveness}}, \textbf{\textit{efficiency}}, and \textbf{\textit{robustness}} over state-of-the-art methods for camouflaged GAD.

\section{Related Work}

\textbf{Graph anomaly detection (GAD)} methods usually rely on graph neural networks (GNNs) to learn discriminative node representations from both attributes and graph structures, and then compute anomaly scores to identify anomalous nodes. For representation learning, anomaly-aware GNN architectures are designed. For example, BWGNN exploits multi-frequency signals~\cite{tang2022rethinking}, while CARE-GNN performs relation-aware neighbor selection to reduce the impact of camouflage~\cite{dou2020enhancing}. For anomaly scoring, a scoring function is typically learned in a supervised manner when anomaly labels are available~\cite{tang2022rethinking,gao2023addressing}. For unsupervised settings, proxy objectives such as reconstruction loss and contrastive learning objectives are commonly adopted~\cite{ding2019deep,pan2023prem}. Recent camouflage-aware GAD methods \citep{dou2020enhancing,liu2021pick,chen2024consistency} address neighbor selection and structural robustness, but still treat camouflage as general noise rather than explicitly modeling the generative mechanism by which anomalous nodes actively construct local homogeneous neighborhoods, leaving structural bias continuously amplified during message passing.

\textbf{Spectral graph learning} \citep{wang2022powerful,levie2018cayleynets,defferrard2016convolutional} decomposes node attribute signals via the graph Laplacian eigenbasis into low-frequency components reflecting neighborhood semantic consistency and high-frequency components capturing local structural heterogeneity, a distinction particularly diagnostic for anomaly detection~\cite{gao2023addressing,he2022convolutional}. Frequency-domain methods such as BWGNN \citep{tang2022rethinking} exploit this property by amplifying or adaptively fusing multi-frequency signals. However, existing approaches focus narrowly on multi-frequency extraction or fusion, overlooking how disguised anomalies systematically distort frequency distributions by suppressing high-frequency deviation while inflating low-frequency similarity with normal nodes~\citep{bo2021beyond}. Moreover, premature compression of dual-frequency embeddings into a single representation severely dilutes cross-frequency semantic divergence signals, rendering disguised anomalies indistinguishable from normal nodes. These two limitations directly motivate the Spatial-Spectral Debiased Representation Learning and Discrepancy-Aware Frequency-Gated Anomaly Scoring proposed in this work.

A detailed literature review is provided in Appendix~\ref{app:A}.

\section{Preliminary}

\noindent\textbf{Notation.} 
Let $\mathcal{G} = (\mathcal{V}, \mathcal{E}, \mathbf{X})$ denote an attributed graph, where $\mathcal{V} = \{v_1, \dots, v_N\}$ is the set of vertices, $\mathcal{E} \subseteq \mathcal{V} \times \mathcal{V}$ is the set of edges, and $\mathbf{X} \in \mathbf{R}^{N \times {d_x}}$ is the vertex attribute matrix, with the $i$-th row $\mathbf{x}_i \in \mathbf{R}^{d_x}$ representing the original feature vector of vertex $v_i$. The topological structure of the graph is represented by the adjacency matrix $\mathbf{A} \in \{0, 1\}^{N \times N}$, where $\mathbf{A}_{ij} = 1$ if and only if $(v_i, v_j) \in \mathcal{E}$. The symmetric normalized Laplacian matrix is defined as $\mathbf{L} = \mathbf{I} - \mathbf{D}^{-1/2} \mathbf{A} \mathbf{D}^{-1/2}$, where $\mathbf{D}$ is the degree matrix. 

\noindent\textbf{Semi-Supervised Graph Anomaly Detection Problem.} 
In the context of graph anomaly detection, each node $v_i$ is associated with a binary label $y_i \in \{0, 1\}$, where $y_i=1$ indicates an anomalous node and $y_i=0$ indicates a normal node.
Given an attributed graph $\mathcal{G}$ and a small set of labeled nodes $\mathcal{V}_L \subset \mathcal{V} \quad (|\mathcal{V}_L| \ll N)$, semi-supervised GAD aims to learn a scoring function $f: \mathcal{V} \rightarrow [0, 1]$. 
The function assigns each node an anomaly score, where anomalous nodes are expected to receive higher scores than normal nodes. 
The learned function is then used to identify anomalous nodes in the unlabeled set $\mathcal{V}_U = \mathcal{V} \setminus \mathcal{V}_L$.

\noindent\textbf{Graph Frequency Analysis and Spectral Filtering.}
Graph frequency analysis interprets node attributes as graph signals over the topology. In the spectral domain, low-frequency components usually encode smooth community-level semantic consistency, while high-frequency components capture local signal variations and structural heterogeneity between neighboring nodes. Such high-frequency heterogeneity is particularly relevant to anomaly detection, since anomalous nodes often exhibit stronger local discrepancies than normal nodes, which can be characterized by a larger Rayleigh quotient. To efficiently extract frequency-specific representations without explicit eigenvalue decomposition, ChebNetII~\cite{he2022convolutional} is a representative  spectral filtering model. ChebNetII approximates graph spectral filters with Chebyshev polynomial bases and can flexibly control low-pass and high-pass responses through learnable filter coefficients, making it suitable for dual-frequency representation learning. More details on graph frequency analysis and ChebNetII spectral filtering are provided in Appendix~\ref{app:pre}.

\section{Methodology}
\begin{figure*}[t]
    \centering
    \includegraphics[width=1\textwidth]{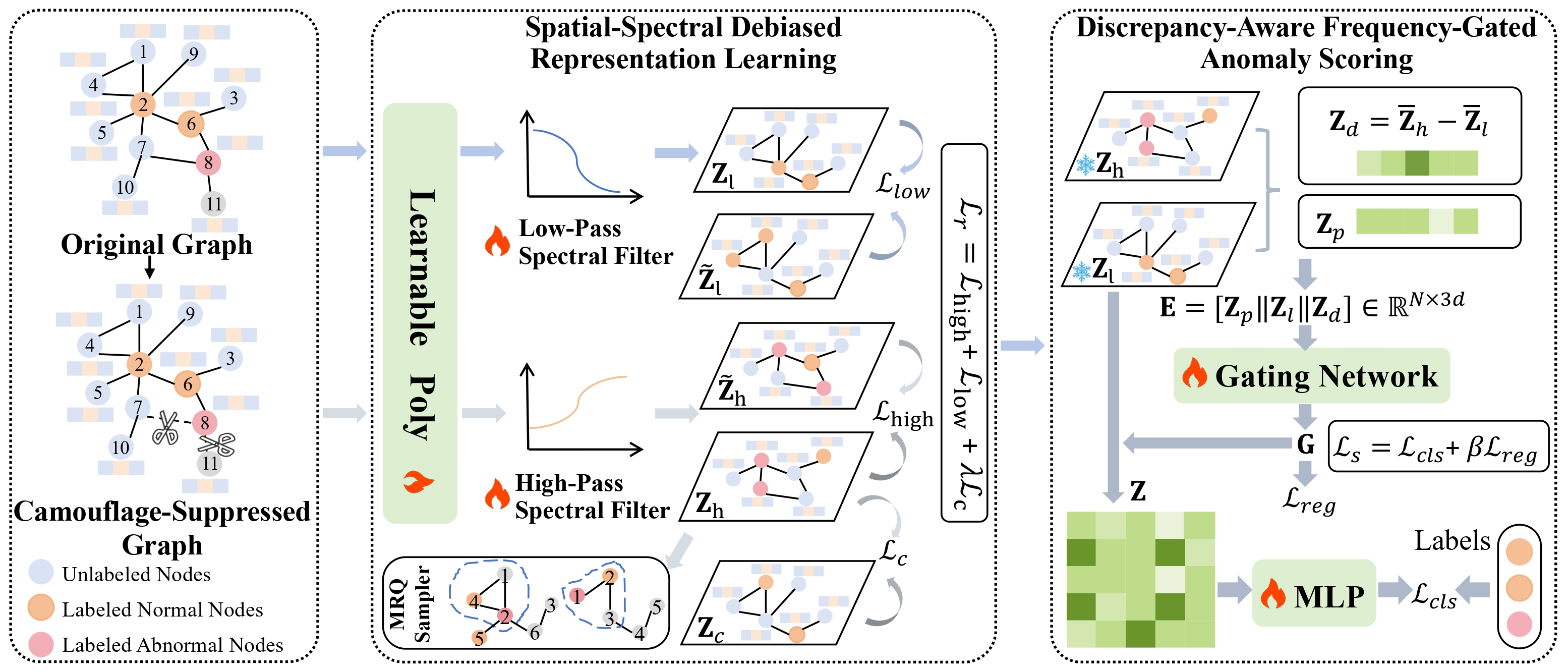}
    \caption{Schematic diagram of the \ourmethod framework. The framework consists of two components: Spatial-Spectral Debiased Representation Learning, which suppresses camouflage-induced structural bias and learns dual-frequency representations, and Discrepancy-Aware Frequency-Gated Anomaly Scoring, which leverages cross-frequency discrepancy to guide adaptive fusion and produce reliable anomaly scores.} 
    \label{fig:2}
\end{figure*}

In this section, we introduce \ourmethod, a \textbf{S}patial-spectral \textbf{A}nd \textbf{F}requency-gated l\textbf{E}arning framework for camouflage-aware \textbf{G}raph \textbf{A}nomaly \textbf{D}etection. As shown in Figure~\ref{fig:2}, \ourmethod consists of two key components: spatial-spectral debiased representation learning and discrepancy-aware frequency-gated anomaly scoring. In \textit{\textbf{spatial-spectral debiased representation learning}}, \ourmethod mitigates camouflage-induced structural bias by jointly performing spatial edge intervention and dual-frequency spectral encoding, thereby learning node representations that preserve both community semantics and local heterogeneity for anomaly discrimination.
With the dual-frequency representation as input, \textbf{\textit{discrepancy-aware gated anomaly scoring}} explicitly models the cross-frequency discrepancy as crucial evidence for fusion, and adaptively transforms such discrepancy into node-wise fusion weights for reliable anomaly scoring. A two-stage training paradigm is adopted to optimize the two components sequentially.

\subsection{Spatial-Spectral Debiased Representation Learning}

In real-world graph data, anomalous nodes tend to camouflage themselves by establishing high-similarity connections with normal nodes, making them locally indistinguishable from benign communities. Such camouflage links can exploit the inherent smoothing effect of conventional message passing, misleading GNNs to aggregate normal-looking neighborhood information and eventually biasing anomalous node representations toward normal communities. To mitigate the camouflage-induced bias, we improve representation learning from both spatial and spectral perspectives. From the \textit{\textbf{spatial}} perspective, we introduce a \textit{camouflage-suppressed graph construction} module that prunes high-similarity edges to prevent anomalous nodes from absorbing normal-looking neighborhood signals. From the \textit{\textbf{spectral}} perspective, we learn representations with a \textit{dual-frequency spectral encoding} module, which jointly captures low-frequency community semantics and high-frequency local heterogeneity. To optimize the learned representations, we further design \textit{frequency-specific contrastive losses} and \textit{debiased consistency loss} for model training, encouraging the model to learn camouflage-robust node representations.

\noindent\textbf{Camouflage-Suppressed Graph Construction.} 
To alleviate the camouflage-induced bias, a simple yet effective strategy is to spatially intervene in these misleading connections. Since camouflaged anomalies tend to disguise themselves by connecting to highly similar normal nodes, our solution directly measures local feature similarity between connected nodes and removes high-similarity edges to construct a camouflage-suppressed graph. 
Specifically, for each non-self-loop edge $(v_i,v_j)\in\mathcal{E}_{ns}$, we compute the cosine similarity between the endpoint features, denoted by $s_{ij}$, as the indicator. 
A larger $s_{ij}$ indicates that the edge is more likely to reinforce local homophily and smooth anomalous nodes toward normal neighborhoods. We then rank all non-self-loop edges in descending order of $s_{ij}$ and select the top $\rho$ proportion as intervention candidates:
\begin{equation}
\mathcal{E}_{\rho}=
\{(v_i,v_j)\in\mathcal{E}_{ns}\mid
\operatorname{rank}_{\downarrow}(s_{ij})\le
\lceil\rho|\mathcal{E}_{ns}|\rceil\},
\end{equation}
where $\rho$ is the edge intervention ratio. Guided by this candidate set, the camouflage-suppressed graph is obtained by removing these high-risk edges, i.e., $\mathcal{G}_c=(\mathcal{V},\mathcal{E}\setminus\mathcal{E}_{\rho},\mathbf{X})$. 

This intervention provides a counterfactual structural view in which the misleading smoothing effect of potential camouflage links is explicitly weakened. As a result, the learned representations are encouraged to preserve anomaly-sensitive local discrepancy rather than being over-smoothed toward normal communities.

\noindent\textbf{Dual-Frequency Spectral Encoding.} 
Although the camouflage-suppressed graph can weaken high-risk smoothing links, directly learning representations from this graph may lead to incomplete representations, as several critical edges may be incorrectly removed in this view. To avoid over-reliance on this debiased view, we take the original graph as the primary structural view and use the camouflage-suppressed graph as a complementary signal for representation learning. 

To further enhance representation learning from a spectral perspective, instead of relying on a single-channel GNN, we introduce a dual-frequency spectral encoding module to disentangle complementary frequency information. The module contains two spectral branches: a low-frequency branch captures smooth community-level semantics, while a high-frequency branch preserves local heterogeneity that is more indicative of camouflaged anomalies. 
To achieve this goal, 
we adopt ChebNetII~\cite{he2022convolutional} as the shared backbone encoder and learn low- and high-frequency representations by controlling the spectral response of polynomial filters:
\begin{equation}
\mathbf{Z}_l=f_{\theta}(\mathbf{A}, \mathbf{X};\alpha_l),\quad
\mathbf{Z}_h=f_{\theta}(\mathbf{A},\mathbf{X};\alpha_h),
\end{equation}
where $\alpha_l$ and $\alpha_h$ denote the low-pass and high-pass filter coefficients, respectively. 
The two branches play different roles in camouflage-aware representation learning.
The low-frequency branch tends to aggregate consistent signals over local neighborhoods, thereby capturing shared semantic context within local communities, which is essential for characterizing the diverse normal patterns in real-world graphs. 
In contrast, the high-frequency branch emphasizes signal variations across adjacent nodes, preserving local heterogeneity and anomaly-sensitive residual signals that may be suppressed by camouflage-induced smoothing. 

\noindent\textbf{Fine-Grained Objectives for Representation Learning.} 
While the dual-frequency encoding architecture can control the structural data source and spectral characteristics of node representations, it would be suboptimal to directly optimize the encoder with the classification loss, since limited labeled nodes may provide insufficient supervision for representation learning. To provide comprehensive and fine-grained guidance for representation learning, we construct an integrated objective with three specialized components, including two frequency-specific contrastive losses for two branches and a debiased consistency loss to align representations with the camouflage-suppressed graph.

\noindent\textbf{\ding{182}~Low-Frequency Contrastive Loss.} 
For the low-frequency branch, the representation should capture the shared semantic context of the graph and remain consistent with the overall community-level structure. To encourage this property, we compute a graph-level global summary as the semantic context and maximize the agreement between node representations and the global summary for low-frequency encoder optimization. Specifically, the global graph summary vector can be calculated by $\mathbf{s}_l=\sigma\left(\frac{1}{N}\sum_{i=1}^{N}\mathbf{z}_l^{(i)}\right)$, 
where $\sigma(\cdot)$ denotes a nonlinear activation function. Taking $\mathbf{s}_l$ as a contrastive anchor, the low-frequency contrastive loss can be calculated by:
\begin{equation}
\mathcal{L}_{low}=-\frac{1}{N}\sum_{i=1}^{N}
\left[
\log\mathcal{D}(\mathbf{z}_l^{(i)},\mathbf{s}_l)+
\log\left(1-\mathcal{D}(\widetilde{\mathbf{z}}_l^{(i)},\mathbf{s}_l)\right)
\right],
\end{equation}
where $\mathcal{D}(\cdot,\cdot)$ is a bilinear discriminator, and $\widetilde{\mathbf{z}}_l^{(i)}$ denotes the low-frequency representation of node $v_i$ under the corrupted view. Here, the corrupted view is generated by randomly permuting node features while keeping the graph topology unchanged~\cite{velickovic2019deep}. With the guidance of the low-frequency contrastive loss, the low-frequency representations can explicitly capture globally shared semantic information.

\noindent\textbf{\ding{183}~MRQ-based High-Frequency Contrastive Loss.}
For the high-frequency branch, the learning goal is to obtain representations that preserve local heterogeneity and anomaly-sensitive residual signals. Nevertheless, using the global summary as the contrastive context may dilute local anomalous discrepancies, which violates the objective of capturing high-frequency local variations. 
To prevent such dilution, we therefore adopt a Maximum Rayleigh Quotient (MRQ) sampler to construct locally heterogeneous summaries to serve as local contrastive anchors. Concretely, we first normalize the node features and then select neighbors with larger local feature discrepancies from each node’s $k$-hop neighborhood to build a sparse MRQ graph. This process approximates the following local heterogeneity criterion:
\begin{equation}
S(v_i) =
\arg\max_{S\subseteq\mathcal{N}_k(v_i)}
\frac{\sum_{v_j\in S}\|\mathbf{x}_i-\mathbf{x}_j\|^2}
{\|\mathbf{x}_i\|^2+\sum_{v_j\in S}\|\mathbf{x}_j\|^2}.
\end{equation}

\noindent Based on the selected locally discrepant neighbors, the local high-frequency context of node $v_i$ is computed by $\mathbf{s}_h^{(i)}=\frac{1}{|S(v_i)|}\sum_{v_j\in S(v_i)}\mathbf{z}_h^{(j)}$, 
and the high-frequency contrastive loss can be computed by:
{\small
\begin{equation}
\mathcal{L}_{high}=-\frac{1}{N}\sum_{i=1}^{N}
\Big[\log\mathcal{D}(\mathbf{z}_h^{(i)},\mathbf{s}_h^{(i)})
+\log\left(1-\mathcal{D}(\widetilde{\mathbf{z}}_h^{(i)},\mathbf{s}_h^{(i)})\right)
\Big],
\end{equation}
}

\noindent where $\widetilde{z}_h^{(i)}$ denotes the high-frequency representation of node $v_i$ under the corrupted feature view. Compared with global summaries, MRQ-based local summaries encourage the high-frequency branch to focus on locally heterogeneous structures that are informative for camouflaged anomalies.

\noindent\textbf{\ding{184}~Debiased Consistency Loss.}
Although high-frequency filtering can capture local heterogeneity, directly learning on the original graph may still be affected by camouflage-induced high-similarity connections. To mitigate this structural dependency, we impose a debiased consistency loss between the original graph and the camouflage-suppressed graph. Taking $z_c^{(i)}$ as the high-frequency representation of node $v_i$ on $\mathcal{G}_c$, the consistency loss is defined as:
\begin{equation}
\mathcal{L}_{c}=\frac{1}{N}\sum_{i=1}^{N}
\left(1-
\frac{\mathbf{z}_h^{(i)}\cdot \mathbf{z}_c^{(i)}}
{\|\mathbf{z}_h^{(i)}\|\cdot\|\mathbf{z}_c^{(i)}\|}
\right).
\end{equation}
By minimizing this loss, the encoder is encouraged to learn high-frequency representations that remain stable after suppressing high-risk smoothing edges. 

The overall objective for representation learning is:
\begin{equation}
\mathcal{L}_{r}=\mathcal{L}_{low}+\mathcal{L}_{high}+\lambda\mathcal{L}_{c},
\end{equation}
where $\lambda$ controls the strength of debiased consistency. In implementation, we optimize the low- and high-frequency objectives in an alternating manner within each epoch, where the high-frequency objective additionally includes the debiased consistency regularization.

\subsection{Discrepancy-Aware Frequency-Gated Anomaly Scoring}

After the representation learning phase, we obtain the low- and high-frequency representations $Z_l$ and $Z_h$, which provide complementary information for camouflage-aware anomaly detection. To produce the anomaly score, a naive solution is to directly concatenate or average them and train a binary classifier. Nevertheless, since the two representations capture different frequency views, direct fusion may obscure the discrepancy between low-frequency semantic consistency and high-frequency local heterogeneity. To address this issue, we introduce a discrepancy-aware frequency-gated anomaly scoring mechanism, which performs adaptive representation fusion with a discrepancy-aware evidence matrix to control the contribution of low- and high-frequency information.

\noindent\textbf{Discrepancy-Aware Evidence Construction.} 
While representations from low- and high-frequency views can provide complementary information, their discrepancy, especially under camouflage scenarios, can play a crucial role in identifying anomalies. Specifically, for normal nodes, low- and high-frequency representations tend to be consistent, resulting in relatively small cross-frequency discrepancy. On the other hand, for camouflaged anomalous nodes, residual local heterogeneity is retained in the high-frequency view, producing discrepancy from the pseudo-homogeneous low-frequency appearance. To explicitly capture this signal, we model the cross-frequency discrepancy as evidence for representation fusion, which can be computed as:

\begin{equation}
\mathbf{Z}_{d}=\overline{\mathbf{Z}}_h-\overline{\mathbf{Z}}_l,
\end{equation}

\noindent where $\overline{\mathbf{Z}}_h$ and $\overline{\mathbf{Z}}_l$ denote the high- and low-frequency representations after LayerNorm, ensuring that the discrepancy is computed on a comparable feature scale. 

Apart from the cross-frequency discrepancy, we also incorporate two additional sources of evidence. The first is the low-frequency representation $\mathbf{Z}_l$, which provides semantic context for each node. The second is the projected raw feature $\mathbf{Z}_{p}=\tanh(\mathbf{X}\mathbf{W}_x)$, with a learnable matrix \(W_x\in\mathbb R^{d_x\times d}\), which preserves original attribute information beyond frequency-transformed embeddings. By concatenating them, the final evidence matrix is:

\begin{equation}
\mathbf{E}=[\mathbf{Z}_{p}\|\mathbf{Z}_l\|\mathbf{Z}_{d}]\in\mathbb{R}^{N\times3d},
\end{equation}

\noindent where $d$ is the dimensionality of node representations.

\noindent\textbf{Frequency-Gated Anomaly Scoring.} 
With the discrepancy-aware evidence, we obtain a fusion gate that controls the node-wise and dimension-wise contributions of low- and high-frequency representations. Specifically, the gate matrix $\mathbf{G}\in[0,1]^{N\times d}$ is generated by a two-layer nonlinear gating network. Guided by this gate matrix, the fused representation can be obtained by:

\begin{equation}
\mathbf{Z}=\mathbf{G}\odot \mathbf{Z}_l+(1-\mathbf{G})\odot \mathbf{Z}_h.
\end{equation}
For each entry, a smaller value of $\mathbf{G}$ indicates stronger reliance on high-frequency heterogeneous information, while a larger value of $\mathbf{G}$ preserves more low-frequency semantic information. Taking the fused representation as input, the anomaly score is predicted by an MLP-based classifier, i.e., $\widehat{\mathbf{y}}=\operatorname{MLP}(\mathbf{Z})$. A binary cross-entropy loss, $\mathcal{L}_{cls}$, is used to optimize the scoring module with supervision from the labeled nodes.

\begin{table*}[t]
\centering

\setlength{\tabcolsep}{4pt}
\renewcommand{\arraystretch}{1.05}
\resizebox{\textwidth}{!}{%
\begin{tabular}{l|cccccccccc}
\toprule
\textbf{Model}  & \textbf{Reddit}       & \textbf{Weibo}   & \textbf{Amazon}   & \textbf{YelpChi}      & \textbf{T-Finance}  & \textbf{Elliptic}      & \textbf{Tolokers}   & \textbf{Questions}   & \textbf{DGraph-Fin}  & \textbf{Avg. Rank} \\ \midrule
GCN      & 56.9±5.9 & 93.5±6.6 & 82.0±0.3 & 51.2±3.7 & 88.3±2.5 & 86.2±1.9 & 64.2±4.8 & 60.0±2.2 & 66.2±2.5    & 13.0      \\
GIN    & 60.0±4.1 & 83.8±8.3   & 91.6±1.7 & 62.9±7.3  & 84.5±4.5 & 88.2±0.9 & 66.8±5.2   & 62.2±2.2 & 65.7±1.8    & 10.5     \\
GAT     & 60.5±3.9  & 86.4±7.7  & 91.7±1.9  & 65.6±4.0  & 85.0±4.5 & 88.5±2.1  & 68.1±3.0   & 62.3±1.4 & 67.2±1.9  & 7.4   \\
ACM    & 60.0±4.3 & 92.5±2.9 & 81.8±7.9 & 61.3±3.8 & 82.2±8.1 & \textbf{90.6±0.8} & 69.3±4.2 & 60.8±4.1 & 67.6±5.3   & 9.2         \\
FAGCN & 60.2±4.1 & 83.4±7.7 & 90.4±1.9 & 62.4±2.9 & 82.6±8.4 & 86.1±3.0 & 68.1±6.6  & 60.8±3.2 & 63.0±3.7   & 12.5      \\
AdaGNN    & 62.0±4.7 & 69.5±4.8 & 90.8±2.2 & 63.2±3.1 & 83.6±2.6 & 85.1±2.8 & 63.3±5.3   & 58.5±4.1 & 67.6±3.7  & 11.9      \\ \midrule
GAS  & 60.6±3.0 & 81.8±7.0  & 91.6±1.9 & 61.1±5.2 & 88.7±1.1 & 89.0±1.4 & 62.7±2.8  & 57.5±4.4& \textbf{69.9±2.0}     & 9.7    \\
DCI   & 61.0±3.1  & 89.3±5.3 & 89.4±3.0 & 64.1±5.3 & 88.0±3.2 & 88.5±1.3 & 67.6±7.1 & 62.2±2.5 & 65.3±2.3   & 9.9       \\
BWGNN  & 57.7±5.0 & 93.6±4.0 & \underline{91.8±2.3} & 64.3±3.4 & 92.1±2.7 & 88.7±1.3 & 68.5±2.7  & 60.2±8.6 & 65.5±3.1    & 8.4     \\ 
GHRN      & 57.5±4.5 & 91.6±4.4 & 90.9±1.9 & 64.5±3.1 & 92.6±0.7 & 89.0±1.3 & 69.0±2.2  & 60.5±8.7 & 67.1±3.0    & 8.2     \\
ConsisGAD      & 59.6±2.8 & 85.0±3.7 & 91.3±2.2 & 66.1±3.8 & 93.3±0.8 & 88.6±1.3 & 68.5±2.0  & \underline{65.7±3.9} & 67.0±2.9    & 6.8       \\
APF      & 60.3±3.5 & \underline{96.3±0.9} & 91.2±0.7 & \underline{68.2±2.1} & 92.5±1.4 & 89.6±1.7 & \underline{72.2±1.1} & 59.3±4.3 & 68.0±1.3    & 5.2       \\
SpaceGNN      & \underline{62.3±1.9} & 94.4±0.9 & 91.1±2.5 & 65.9±2.8 & \underline{93.4±1.0} & 88.5±1.2 & 68.9±2.6  & \textbf{66.0±1.8} & 63.9±3.7   & 5.8     \\
RHO      & 62.0±0.1 & 73.7±0.3 & 89.3±0.4 & 49.8±0.5 & 76.5±0.1 & 77.9±0.6 & 43.4±0.3  & 49.5± 0.4 & 60.3±1.3    & 15.2      \\
CARE-GNN      & 58.9±3.3 & 94.2±1.5 & 90.6±0.1 & 65.1±0.2 & 90.1±1.8 & 87.2±1.6 & 66.9±2.7   & 60.8±2.2  & 65.9±1.9   & 10.1    \\
PC-GNN      & 59.8±3.1 & 94.8±1.2 & 91.5±0.4 & 66.0±0.8 & 90.8±1.5 & 87.9±1.4 & 67.8±2.5 & 61.5±2.0 & 66.8±1.7    & 7.8       \\ \midrule

\textbf{\ourmethod}      & \textbf{66.2±2.5} & \textbf{98.0±0.8} & \textbf{91.9±1.2} & \textbf{68.3±3.2} & \textbf{94.1±0.6} & \underline{89.7±1.1} & \textbf{72.3±1.6}    & 63.8±4.7 & \underline{68.4±0.8}   & \textbf{1.4}   \\
\bottomrule
\end{tabular}%
}
\caption{ Comparison of AUROC (\%) across models. The best and second-best models are highlighted in \textbf{bold} and \underline{underlined}.}
\label{tab:1}
\end{table*}

\noindent\textbf{Gate Regularization.}
To guide the fusion behavior under sparse supervision, we regularize the node-level average gate value $g_i=\frac{1}{d}\sum_{j=1}^{d}\mathbf{G}_{ij}$ (corresponding to low-frequency gate) with class-aware target behaviors. 

Since anomalous nodes are expected to rely more on high-frequency heterogeneity, their low-frequency gate values should be smaller than those of normal nodes. We assign class-specific gate targets $p^a$ and $p^n$ for anomalous and normal nodes, respectively, with $p^a\le p^n$. Let $\ell(g,p)=p\log g+(1-p)\log(1-g)$, the gate regularization loss is:
{\small
\begin{equation}
\mathcal{L}_{reg}
= -\frac{1}{|\mathcal{V}_L|}
(
\sum_{v_i\in\mathcal{V}_L,\,y_i=1}\ell(g_i,p^a)
+
\sum_{v_i\in\mathcal{V}_L,\,y_i=0}\ell(g_i,p^n)).
\end{equation}
}

The overall loss of scoring module is:
\begin{equation}
\mathcal{L}_{s}=\mathcal{L}_{cls}+\beta\mathcal{L}_{reg},
\end{equation}
where $\beta$ controls the contribution of gate regularization. Notably, we train the representation learning module and the scoring module in a two-stage manner, which improves training stability under sparse supervision. 
The algorithm and complexity analysis of \ourmethod are provided in Appendices \ref{app:D} and \ref{app:complex}, respectively.

\section{Experiments}

\subsection{Experimental Setup}

\noindent\textbf{Datasets.} Following GADBench~\cite{tang2023gadbench}, we evaluate on nine real-world datasets across social (Reddit, Weibo, Questions), e-commerce (Tolokers, Amazon, YelpChi), and financial domains (T-Finance, Elliptic, DGraph-Fin), with detailed statistics provided in Appendix \ref{app:B}.

\noindent\textbf{Baselines and Evaluation Metrics.} We compare \ourmethod with two types of baselines: \ding{182}~GNN models, including GCN \citep{kipf2016semi}, GIN \citep{xu2018powerful}, GAT \citep{velivckovic2018graph}, ACM \citep{luan2022revisiting}, FAGCN \citep{bo2021beyond} and AdaGNN \citep{dong2021adagnn}; \ding{183}~Supervised GAD methods, including GAS \citep{li2019spam}, DCI \citep{wang2021decoupling}, ConsisGAD \citep{chen2024consistency}, BWGNN \citep{tang2022rethinking}, GHRN \citep{gao2023addressing}, SpaceGNN \citep{dong2025spacegnn}, RHO~\citep{ai2026semi}, CARE-GNN~\citep{dou2020enhancing} and PC-GNN \citep{liu2021pick}, APF \citep{liu2026towards}. Following GADBench, we adopt its recommended baseline hyperparameters and report the mean and standard deviation of AUROC and AUPRC over 5 independent runs with random splits, with further details provided in Appendix \ref{app:B}. 

\subsection{Experimental Results and Analysis}

\noindent\textbf{Performance Comparison.} 
The major comparison results are shown in Table~\ref{tab:1} (more results are in Appendix~\ref{app:main_result}, and significant analysis is shown in Appendix~\ref{app:sig}), leading to the following findings. 
\ding{182}~\ourmethod achieves the best performance on most datasets and remains highly competitive on the others, demonstrating its consistent advantage across different application scenarios. 
\ding{183}~Compared with both general GNN backbones and specialized GAD methods, \ourmethod shows more balanced performance across datasets with different graph scales, anomaly ratios, and application domains. This indicates the strong generalization capability of \ourmethod. 
\ding{184}~The improvement is particularly evident on business review datasets and financial fraud networks. This indicates that \ourmethod effectively handles camouflage-prone scenarios, validating the benefits of structural debiasing and frequency-adaptive scoring. 

\begin{table}[t]
\centering
\resizebox{\linewidth}{!}{%
\begin{tabular}{l|ccccc}
\toprule
\textbf{Variant} & 
\textbf{Reddit} & 
\textbf{Amazon} & 
\textbf{YelpChi} & 
\textbf{Elliptic} & 
\textbf{DGraph-Fin} \\
\midrule
\ourmethod &
\textbf{66.2$\pm$2.5} & 
\textbf{91.9$\pm$1.2} & 
\textbf{68.3$\pm$3.2} & 
\textbf{89.7$\pm$1.1} & 
\textbf{68.4$\pm$0.8} \\
\midrule
w/o $\mathcal{L}_c$ &
61.3$\pm$2.5 & 
90.3$\pm$0.8 & 
66.8$\pm$3.3 & 
87.4$\pm$1.3 & 
63.2$\pm$0.5 \\

w/o $\mathbf{Z}_H$ &
61.6$\pm$3.2 & 
90.8$\pm$0.9 & 
67.1$\pm$3.6 & 
87.1$\pm$1.8 & 
58.5$\pm$0.1 \\

w/o $\mathbf{Z}_L$ &
60.3$\pm$2.6 & 
89.9$\pm$1.5 & 
62.7$\pm$3.9 & 
77.6$\pm$2.3 & 
67.4$\pm$0.1 \\

w/o GF &
62.8$\pm$2.6 & 
90.7$\pm$1.8 & 
63.7$\pm$3.6 & 
87.9$\pm$2.2 & 
65.1$\pm$0.7 \\

w/o $\mathbf{Z}_d$ &
65.3$\pm$2.8 & 
91.0$\pm$1.7 & 
64.4$\pm$3.5 & 
89.2$\pm$1.1 & 
65.6$\pm$2.4 \\

w/o $\mathbf{L}_{reg}$ &
64.5$\pm$2.4 & 
90.3$\pm$3.1 & 
64.8$\pm$3.0 & 
89.1$\pm$1.3 & 
67.0$\pm$1.0 \\

\bottomrule
\end{tabular}%
}
\caption{Ablation study on critical components of \ourmethod. Results are reported in AUROC (\%).}
\vspace{-2mm}
\label{tab:ablation_compact}
\end{table}

\begin{figure*}[t]
    \vspace{-2mm}
    \centering
    \newcommand{\figheight}{3.4cm}

    \begin{subfigure}[b]{0.24\textwidth}
        \centering
        \includegraphics[width=\textwidth,,keepaspectratio]{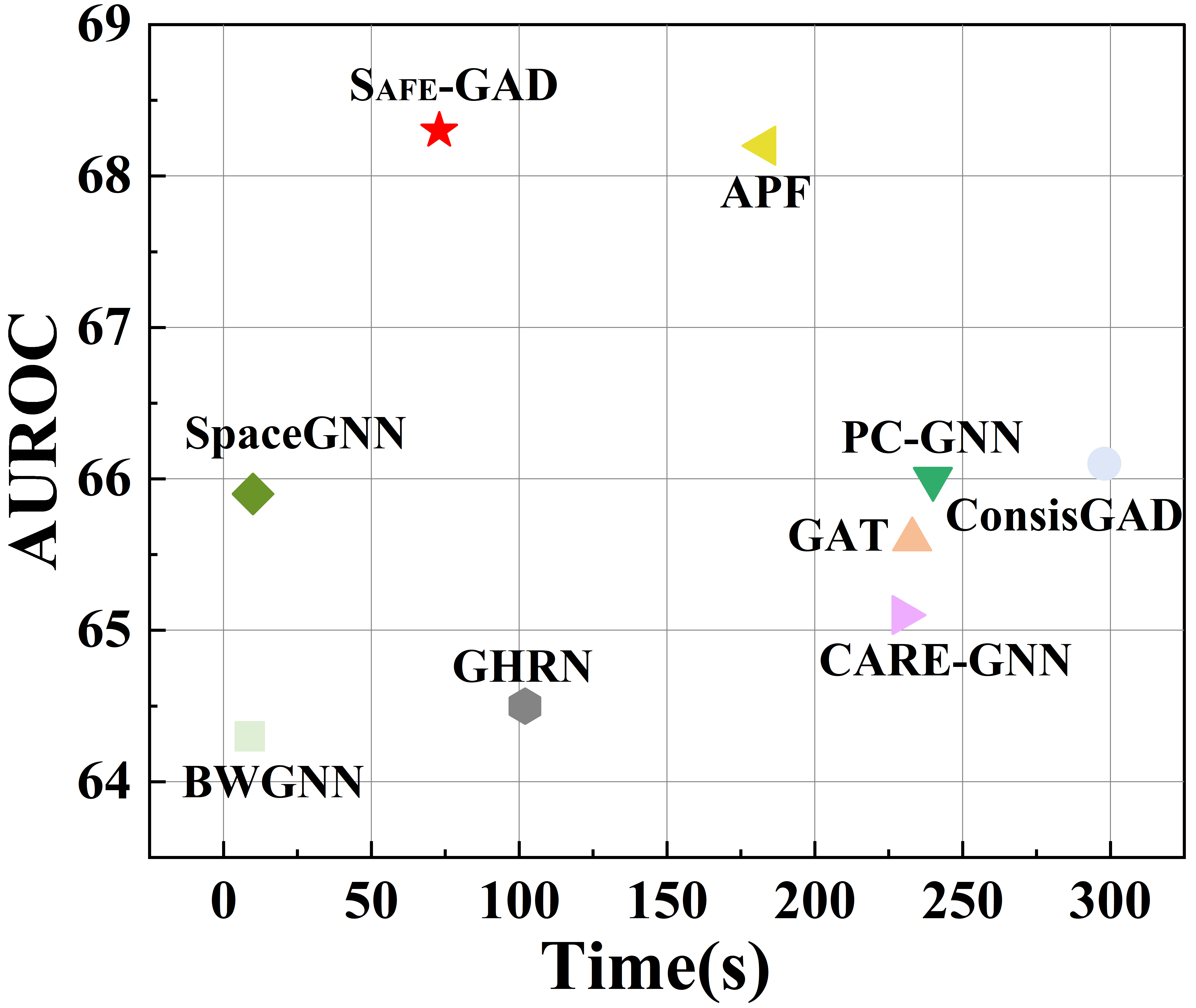}
        \caption{Efficiency on YelpChi}
        \label{fig:efficiency_yelpchi}
    \end{subfigure}
    \hfill
    \begin{subfigure}[b]{0.24\textwidth}
        \centering
        \includegraphics[height=\figheight,keepaspectratio]{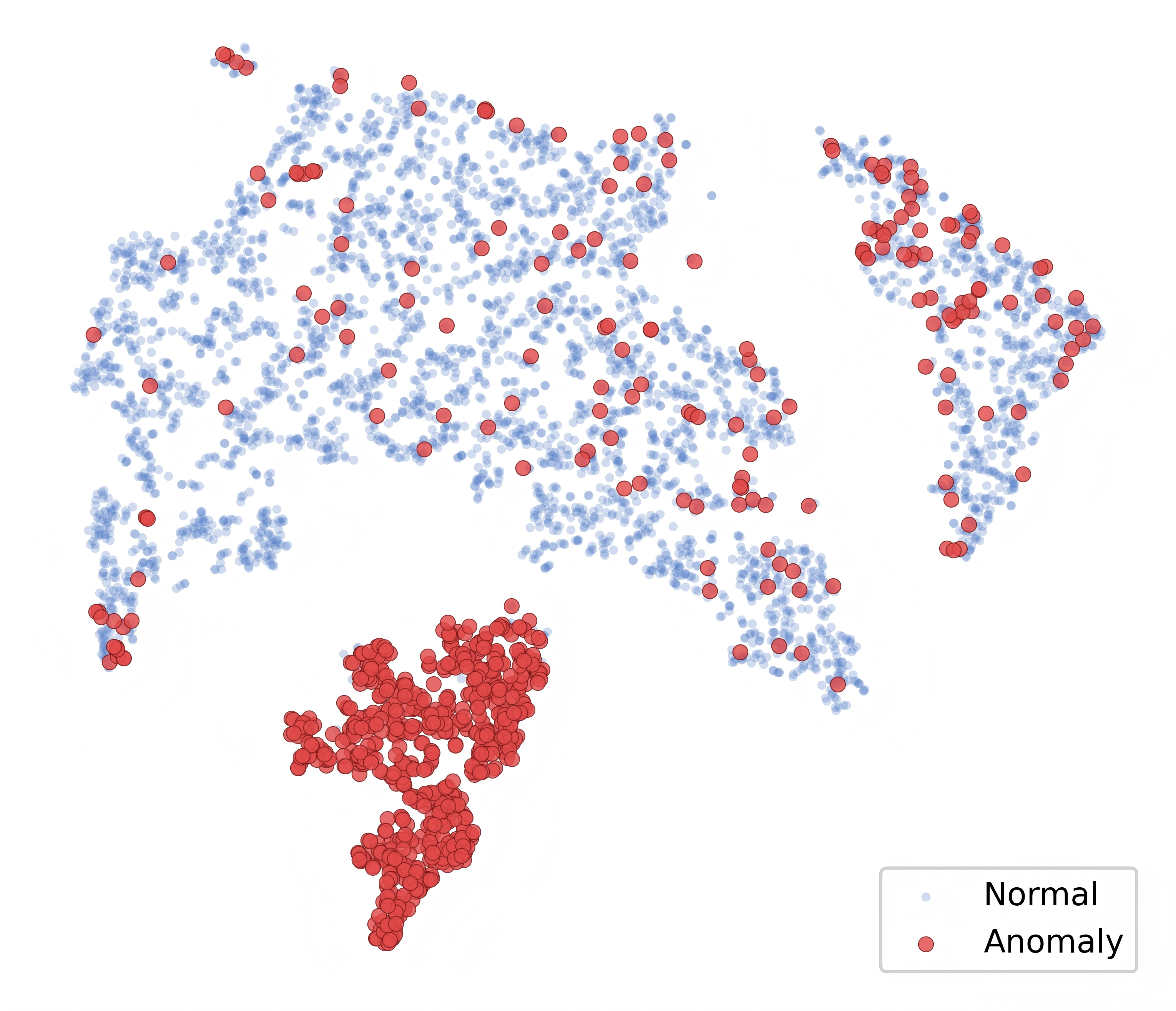}
        \caption{Visualization on Amazon}
        \label{fig:tsne_amazon_compact}
    \end{subfigure}
        \hfill
    \begin{subfigure}[b]{0.24\textwidth}
        \centering
        \includegraphics[width=\textwidth,keepaspectratio]{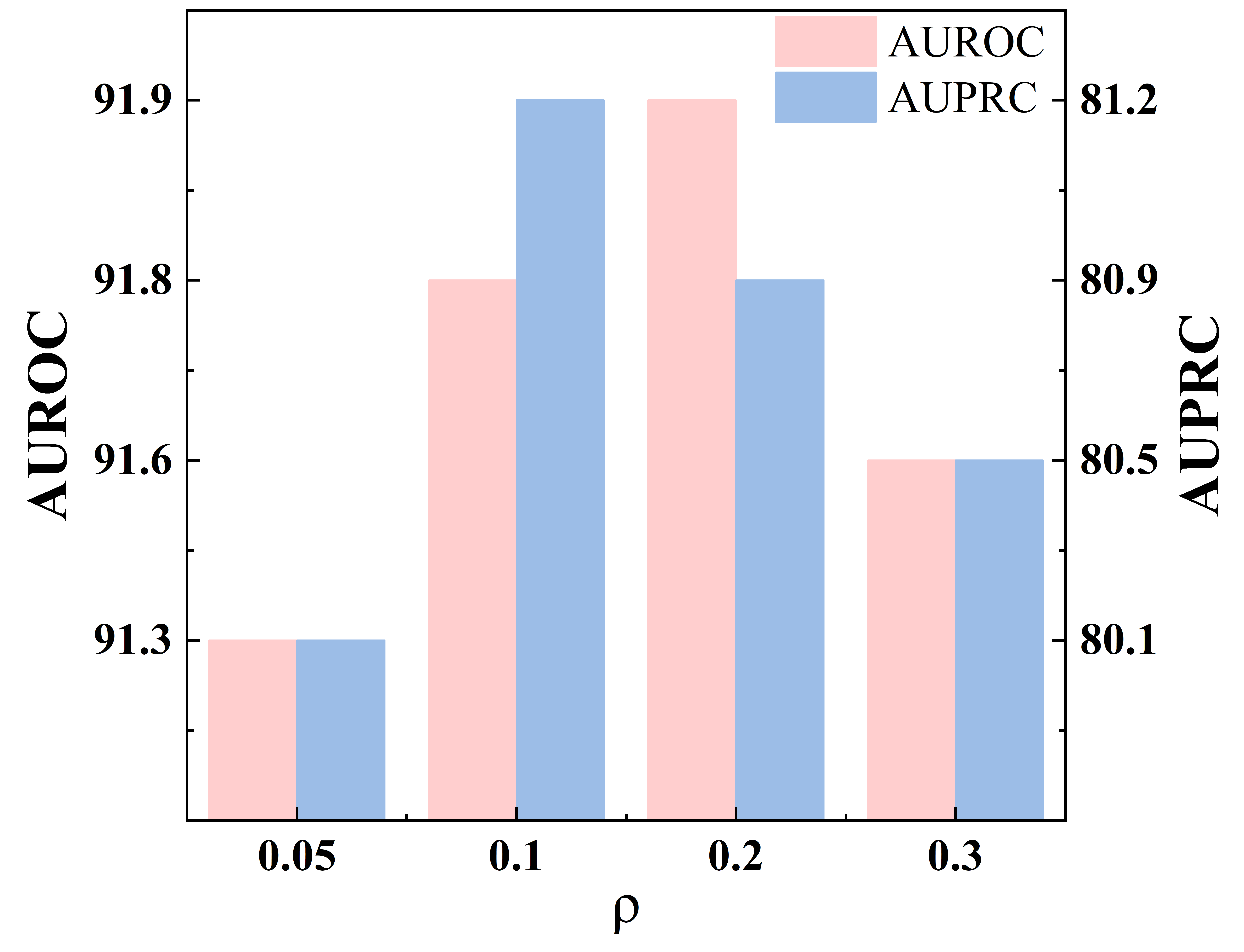}
        \caption{Effect of $\rho$ on Amazon}
        \label{fig:rho_amazon}
    \end{subfigure}
    \hfill
    \begin{subfigure}[b]{0.24\textwidth}
        \centering
        \includegraphics[width=\textwidth,keepaspectratio]{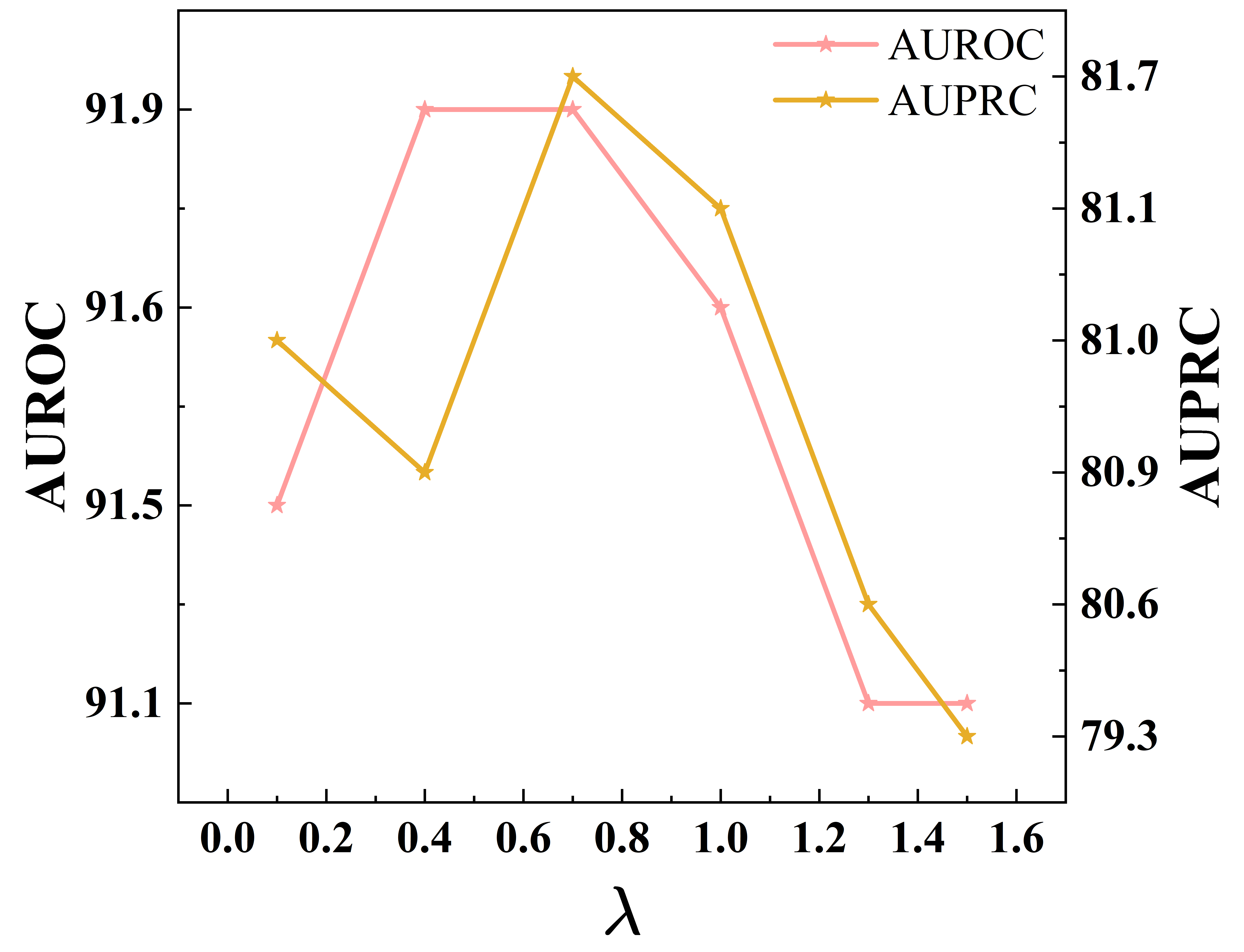}
        \caption{Effect of $\lambda$ on Amazon}
        \label{fig:lambda_amazon}
    \end{subfigure}

    \caption{Further analysis of \ourmethod, including (a)~efficiency analysis, (b)~visualization, and (c,d) parameter study.}
    \label{fig:analysis_compact}
\end{figure*}

\noindent\textbf{Ablation Study.} 
To validate the contribution of each component, we remove the key designs in \ourmethod, including consistency loss $\mathcal{L}_c$, low-frequency branch $\mathbf{Z}_L$, high-frequency branch $\mathbf{Z}_H$, gated fusion (GF), cross-frequency discrepancy $\mathbf{Z}_d$, and gate regularization $\mathcal{L}_{reg}$.
Table~\ref{tab:ablation_compact} reports the ablation results (more results in Appendix~\ref{app:abl}), with the below observations.  \ding{182}~Removing $\mathcal{L}_{c}$ consistently degrades performance across datasets, validating spatial debiasing.  \ding{183}~Removing either encoding branch degrades performance, confirming their complementary roles. 
\ding{184}~Replacing GF with mean fusion also reduces performance, showing the necessity of adaptively weighting cross-frequency divergence.
\ding{185}~Removing $\mathbf{Z}_d$ or $\mathcal{L}_{reg}$ also degrades performance, validating explicit cross-frequency discrepancy modeling and class-aware gate regularization, respectively.

\begin{table}[t]
  \centering

  \setlength{\tabcolsep}{4.5pt}
  \resizebox{\columnwidth}{!}{%
  \begin{tabular}{l| ccc ccc}
    \toprule
    \multirow{2}{*}{$r$} & \multicolumn{3}{c}{\textbf{Amazon}} & \multicolumn{3}{c}{\textbf{T-Finance}} \\
    \cmidrule(lr){2-4} \cmidrule(lr){5-7}
    & \textbf{ConsisGAD} & \textbf{RHO} & \textbf{\ourmethod} 
    & \textbf{ConsisGAD} & \textbf{RHO} & \textbf{\ourmethod} \\
    \midrule
    {0.1} & $89.8\pm2.3$ & $88.2\pm3.0$ & \textbf{91.8$\pm$0.6} 
    & $91.2\pm0.5$ & $75.2\pm5.2$ & \textbf{93.8$\pm$2.5} \\
    
    {0.2} & $84.6\pm3.0$ & $87.5\pm3.3$ & \textbf{91.7$\pm$1.5} 
    & $88.6\pm0.1$ & $73.5\pm3.8$ & \textbf{93.1$\pm$2.6} \\
    
    {0.3} & $83.2\pm2.1$ & $85.1\pm2.5$ & \textbf{91.1$\pm$1.1} 
    & $87.9\pm0.8$ & $71.1\pm4.0$ & \textbf{92.5$\pm$1.8} \\
    
    {0.4} & $82.7\pm1.2$ & $84.4\pm1.2$ & \textbf{90.5$\pm$1.8} 
    & $85.1\pm0.9$ & $68.9\pm4.5$ & \textbf{92.2$\pm$2.7} \\
    \bottomrule
  \end{tabular}%
  }
  \caption{Robustness under different camouflage intensities. Results are reported in AUROC (\%).}
  \label{tab:3}
  \vspace{-2mm}
\end{table}

\noindent\textbf{Efficiency Analysis.}
To further evaluate the efficiency of \ourmethod, we compare its running time and detection performance with representative baselines on the YelpChi dataset. As shown in Figure \ref{fig:efficiency_yelpchi}, 
\ourmethod achieves the highest AUROC among all compared methods while maintaining a moderate running time. 
Some strong GAD baselines, such as ConsisGAD, require substantially more running time but achieve lower AUROC. These results demonstrate that \ourmethod achieves a favorable efficiency–effectiveness trade-off without excessive computational cost.

\noindent\textbf{Robustness under Severe Camouflage.}
To evaluate the robustness of \ourmethod under different camouflage intensities, we inject high-similarity edges into the original graph with ratios $r$ to simulate camouflaged anomalies and compare \ourmethod with two representative baselines. 
As shown in Table \ref{tab:3}, we can see that: \ding{182}~Increasing the camouflage ratio consistently degrades the performance of existing methods, especially for baseline methods. 
\ding{183}~\ourmethod remains stable across all camouflage densities, with AUROC degradation no larger than 1.6\% on both datasets. This demonstrates that \ourmethod is less sensitive to intensified camouflage. 

\noindent\textbf{Visualization.} 
To further examine the discriminative ability of the cross-frequency discrepancy signal $Z_{d}$, we visualize its representations on Amazon dataset in Figure~\ref{fig:tsne_amazon_compact} (more results in Appendix \ref{app:Visualization}). 

Anomalous nodes exhibit clear local clustering patterns in the $Z_{d}$ space, while normal nodes are more widely distributed. These visualization results confirm that camouflaged anomalies exhibit clear cross-frequency mismatch, and explicitly encoding such discrepancy yields more anomaly-sensitive representations.

\noindent\textbf{Parameter Sensitivity.}
This experiment analyzes the sensitivity of two key hyperparameters in \ourmethod: the edge intervention ratio $\rho$ and the weight of consistency loss $\lambda$. We report the representative results on the Amazon dataset in Figures \ref{fig:rho_amazon} and \ref{fig:lambda_amazon}, while additional results on more datasets are provided in Appendix \ref{app:param}.

\noindent\ding{182}~\textbf{Effect of the edge intervention ratio $\boldsymbol{\rho}$.}
The hyperparameter $\rho$ controls the proportion of high-similarity edges removed when constructing the camouflage-suppressed graph. As shown in Figure~\ref{fig:rho_amazon}, 
a small $\rho$ may insufficiently suppress camouflage-induced structural bias, while an overly large $\rho$ may damage useful structural semantics. Overall, a moderate intervention ratio generally leads to better performance. 
\noindent\ding{183}~\textbf{Effect of the weight of consistency loss $\boldsymbol{\lambda}$.}
The hyperparameter $\lambda$ controls the strength of the debiased consistency loss. As shown in Figure 3d, performance generally follows an inverted U-shaped trend. When $\lambda$ is too small, the weak consistency constraint may leave the model reliant on biased neighborhoods. Conversely, an overly large $\lambda$ may suppress the mutual-information objective and weaken the discriminative capacity of representations.

\section{Conclusion}

In this paper, we study graph anomaly detection (GAD) under camouflaged anomalies, where camouflage-induced structural bias misleads message passing and cross-frequency discrepancy must be preserved for reliable anomaly scoring. To address these challenges, we propose \ourmethod, a camouflage-aware GAD framework. \ourmethod introduces a spatial-spectral debiased representation learning module to learn camouflage-resistant node representations, followed by a discrepancy-aware frequency-gated scoring module to produce reliable anomaly scores. Extensive experiments on nine real-world datasets demonstrate that \ourmethod consistently outperforms baselines and shows strong effectiveness, efficiency, and robustness. 
\textbf{Future work} will explore more adaptive and generalizable camouflage modeling mechanisms for dynamic, heterogeneous, and large-scale GAD scenarios.

\section{Acknowledgments}
This work was supported by the Key Research and Development Program of the Xinjiang Uygur Autonomous Region (2025B03043) and the Xinjiang Uygur Autonomous Region "Tianchi Talents" Introduction Program.

\bibliography{aaai2027}
\clearpage
\section{ Appendix}

\appendix  

\setcounter{secnumdepth}{2}
\setcounter{section}{0}
\renewcommand{\thesection}{\Alph{section}}
\renewcommand{\thesubsection}{\Alph{section}.\arabic{subsection}}
\renewcommand{\thesubsubsection}{\Alph{section}.\arabic{subsection}.\arabic{subsubsection}}

\section{Extended Related Work}
\label{app:A}

\subsection{Graph Anomaly Detection}
\label{app:A.1}

Graph anomaly detection \citep{ma2021comprehensive,qiao2025deep} aims to identify nodes whose attributes, structures, or behaviors deviate from normal patterns in attributed graphs. Most existing methods follow a representation--scoring paradigm: they first learn node representations from graph topology and node attributes, and then compute anomaly scores or classification probabilities for anomaly detection.

For representation learning, general GNN backbones, such as GCN \citep{kipf2016semi}, GIN \citep{xu2018powerful}, and GAT \citep{velivckovic2018graph}, aggregate neighborhood information to encode structural and attribute patterns. Although these models provide effective graph representation learners, their message-passing mechanism may over-smooth anomalous nodes toward normal communities when camouflage connections exist. To improve representation learning under complex graph patterns, several GNN variants introduce adaptive or frequency-aware aggregation mechanisms. For example, ACM \citep{luan2022revisiting}, FAGCN \citep{bo2021beyond}, and AdaGNN \citep{dong2021adagnn} adjust the contribution of different neighborhood signals, while BWGNN \citep{tang2022rethinking} exploits multi-frequency graph signals to capture anomaly-related spectral information. In addition, anomaly-oriented GAD methods further tailor representation learning to abnormal patterns. GAS \citep{li2019spam} and DCI \citep{wang2021decoupling} decouple or refine representation learning for anomaly detection, while CARE-GNN \citep{dou2020enhancing} and PC-GNN \citep{liu2021pick} select informative neighbors to alleviate the influence of camouflage or class imbalance. ConsisGAD \citep{chen2024consistency} improves structural robustness through consistency regularization, and GHRN \citep{gao2023addressing} and SpaceGNN \citep{dong2025spacegnn} enhance anomaly detection by modeling heterophily-aware or multi-space graph information.

For anomaly scoring, supervised GAD methods \citep{zheng2021generative} usually learn a classifier or scoring function with the available anomaly labels, mapping node representations into anomaly probabilities. This strategy is effective when labeled anomalies are available, but its reliability largely depends on the discriminability of the learned representations. Under camouflaged anomaly settings, anomalous nodes may actively connect to feature-similar normal nodes \citep{xiong2025noisehgnn}, making their representations less distinguishable after message passing and causing conventional scoring functions to underestimate their abnormality. Existing camouflage-aware methods \citep{zhang2023temporal} improve neighbor selection, graph robustness \citep{freitas2022graph}, or label-efficient learning, but they still mainly regard camouflage as noisy neighborhood information, paying less attention to how locally homogeneous neighborhoods induce structural bias in both representation learning and anomaly scoring. Different from these methods, \ourmethod jointly addresses the two stages by learning camouflage-resistant spatial-spectral representations and deriving reliable anomaly scores through discrepancy-aware frequency-gated fusion.

\subsection{Spectral Graph Learning}
\label{app:A.2}

Spectral graph learning interprets node attributes as graph signals \citep{isufi2024graph} and decomposes them through the eigenbasis of the graph Laplacian \citep{wang2022powerful}. Low-frequency components capture smooth community-level semantics, whereas high-frequency components reflect local structural heterogeneity. This distinction is particularly useful for anomaly detection, since anomalous nodes often exhibit local inconsistency with their neighborhoods \citep{liu2025adaptive}.

Spectral GNNs provide effective tools for frequency-aware representation learning. ChebNet approximates spectral convolution with Chebyshev polynomials, GCN \citep{kipf2016semi} can be viewed as a first-order localized spectral approximation, BernNet \citep{he2021bernnet} improves filter flexibility with Bernstein polynomial bases, and ChebNetII \citep{he2022convolutional} enhances approximation stability through interpolation-based optimization. These models enable the extraction of both low-frequency semantic information and high-frequency heterogeneity signals.

Recent frequency-domain anomaly detection methods further verify the importance of high-frequency signals. BWGNN \citep{tang2022rethinking} amplifies anomaly-related frequency components through Beta wavelet filters, while AMNet \citep{chai2022can} adaptively fuses multi-band frequency information. However, existing methods mainly focus on frequency extraction or fusion, with limited consideration of how disguised anomalies distort frequency distributions. Specifically, camouflaged anomalies may inflate low-frequency similarity by connecting to normal nodes, while their residual abnormality remains in high-frequency components. Moreover, directly compressing multi-frequency representations may dilute such cross-frequency discrepancy. Motivated by this limitation, \ourmethod introduces structural debiasing and discrepancy-aware gated fusion to preserve anomaly-sensitive frequency divergence.

\section{Graph Frequency Analysis and Cheb-
NetII Spectral Filtering}\label{app:pre}

\noindent\textbf{Graph Frequency-Domain Analysis.} 
The graph Fourier transform of a graph signal $\mathbf{x} \in \mathbb{R}^N$ is defined as $\hat{\mathbf{x}} = \mathbf{U}^\top \mathbf{x}$ , where $\mathbf{U} = [\mathbf{u}_1, \dots, \mathbf{u}_N]$ is the orthogonal eigenvector matrix obtained from the eigendecomposition of the normalized graph Laplacian $\mathbf{L} = \mathbf{U}\mathbf{\Lambda}\mathbf{U}^\top$, and $\mathbf{\Lambda} = \text{diag}(\lambda_1, \dots, \lambda_N)$ is the matrix of corresponding eigenvalues. Frequency-domain filtering of the graph signal can be expressed as: $\mathbf{x}' = \mathbf{U} h(\mathbf{\Lambda}) \mathbf{U}^\top \mathbf{x}$, where h is the filter function. When $h(\lambda)$ is large at small eigenvalues, the filter extracts low-frequency components, corresponding to the smooth semantic consistency signal of a node within the community; when $h(\lambda)$ is large at large eigenvalues, the filter extracts high-frequency components, corresponding to the local structural heterogeneity signal between a node and its neighbors. The spectral variation of a nonzero graph signal can be quantified by its Rayleigh quotient: $$\mathcal{R}(\mathbf{x}) = \frac{\mathbf{x}^\top \mathbf{L} \mathbf{x}}{\mathbf{x}^\top \mathbf{x}}.$$ A higher Rayleigh quotient indicates greater variation of the graph signal over the underlying topology, corresponding to stronger high-frequency components. This provides the theoretical basis for the identification of disguised anomalies using high-frequency components in this paper.

\noindent\textbf{ChebNetII Spectral Filter.} 
To avoid the high computational cost of directly computing the eigenvalue decomposition, ChebNetII utilizes a Chebyshev polynomial basis to design a polynomial spectral filter. For a ChebNetII of order \(K\), the spectral filter is expressed as a linear combination of Chebyshev polynomials: $h(\tilde{\mathbf{L}}) = \sum_{k=0}^{K} c_k T_k(\tilde{\mathbf{L}})$. Here, $\tilde{\mathbf{L}} = \mathbf{L} - \mathbf{I}$ denotes the shifted Laplacian matrix, $T_k(\cdot)$ represents the kth-order Chebyshev polynomial, and $c_k$ is a coefficient obtained through Chebyshev interpolation. By imposing decreasing and increasing constraints on the filter responses at ordered Chebyshev interpolation nodes, ChebNetII can approximate flexible low-pass and high-pass spectral filters, respectively, thereby enabling frequency-specific control for dual-frequency representation learning.

\section{Algorithm}
\label{app:D}
We provide the algorithm of our \ourmethod in Algorithm \ref{alg:safegad}. The overall framework follows a two-stage optimization pipeline. In the first stage, \ourmethod constructs the camouflage-suppressed graph and performs spatial-spectral debiased representation learning with low-frequency contrastive loss, high-frequency contrastive loss, and debiased consistency regularization. In the second stage, the learned encoder is frozen, and the discrepancy-aware frequency-gated scoring module is optimized using labeled nodes. This procedure clearly separates camouflage-resistant representation learning from supervised anomaly scoring, which improves training stability under limited supervision.

\begin{algorithm}[!t]
\caption{Training Procedure of \textsc{Safe-GAD}}
\label{alg:safegad}

\textbf{Input:} Attributed graph
$\mathcal{G}=(\mathcal{V},\mathcal{E},\mathbf{X})$,
training and validation sets $\mathcal{V}_L$,
$\mathcal{V}_{val}$ with labels,
edge intervention ratio $\rho$,
loss weights $\lambda,\beta$, gate targets $p_a,p_n$ \\
\textbf{Output:} Anomaly predictions $\hat{\mathbf{y}}$

\textbf{Phase 1: Spatial-Spectral Debiased Representation Learning}

\begin{algorithmic}[1]

\State Initialize encoder $f_\theta$, filter parameters
$\alpha_l,\alpha_h$, and discriminators $D_{low},D_{high}$

\State Construct camouflage-suppressed graph $\mathcal{G}_c$
via Eq.~(1) and precompute MRQ neighbor sets
$\{S(v_i)\}_{v_i\in\mathcal{V}}$ via Eq.~(4)

\While{not converged}

    \State Generate corrupted features
    $\widetilde{\mathbf{X}}=\mathrm{Permute}(\mathbf{X})$

    \State Compute $\mathbf{Z}_l,\widetilde{\mathbf{Z}}_l$
    on $(\mathbf{A},\mathbf{X})$ and
    $(\mathbf{A},\widetilde{\mathbf{X}})$ via Eq.~(2)

    \State Update $\theta,\alpha_l,D_{low}$
    by minimizing $\mathcal{L}_{low}$ (Eq.~3)

    \State Compute $\mathbf{Z}_h,\widetilde{\mathbf{Z}}_h,
    \mathbf{Z}_c$ on $(\mathbf{A},\mathbf{X})$,
    $(\mathbf{A},\widetilde{\mathbf{X}})$, and
    $(\mathbf{A}_c,\mathbf{X})$ via Eq.~(2)

    \State Update $\theta,\alpha_h,D_{high}$
    by minimizing $\mathcal{L}_{high}+\lambda\mathcal{L}_c$
    (Eqs.~5--6)

\EndWhile

\Statex \textbf{Phase 2: Discrepancy-Aware Frequency-Gated Anomaly Scoring}

\State Freeze $f_\theta,\alpha_l,\alpha_h$ and obtain
$\mathbf{Z}_l,\mathbf{Z}_h$ for all nodes

\State Normalize $\mathbf{Z}_l,\mathbf{Z}_h$ via LayerNorm
and compute $\mathbf{Z}_d=\mathbf{Z}_h-\mathbf{Z}_l$
via Eq.~(8)

\State Initialize $\mathbf{W}_x$, $\mathrm{MLP}_{gate}$,
and $\mathrm{MLP}_{cls}$

\While{not converged}

    \State Compute $\mathbf{Z}_p=\tanh(\mathbf{X}\mathbf{W}_x)$
    and $\mathbf{E}=[\mathbf{Z}_p\Vert\mathbf{Z}_l
    \Vert\mathbf{Z}_d]$ via Eq.~(9)

    \State Generate $\mathbf{G}=\sigma(\mathrm{MLP}_{gate}
    (\mathbf{E}))$ and fuse representations via Eq.~(10)

    \State Predict anomaly probabilities
    $\hat{\mathbf{y}}=\mathrm{MLP}_{cls}(\mathbf{Z})$

    \State Compute binary cross-entropy loss $\mathcal{L}_{cls}$
    and gate regularization loss $\mathcal{L}_{reg}$
    on $\mathcal{V}_L$ via Eq.~(11) for the latter

    \State Update scoring parameters by minimizing
    $\mathcal{L}_s=\mathcal{L}_{cls}+\beta\mathcal{L}_{reg}$
    via Eq.~(12)

    \State Save the best checkpoint based on validation AUROC
    at evaluation epochs

\EndWhile

\Statex \textbf{return} Anomaly predictions
$\hat{\mathbf{y}}$ from the best validation checkpoint

\end{algorithmic}
\end{algorithm}

\section{Complexity Analysis}\label{app:complex}

\ourmethod's complexity mainly comes from three parts: auxiliary graph construction, dual-frequency representation learning, and discrepancy-aware frequency-gated scoring. The camouflage-suppressed graph is constructed once by computing feature similarities on non-self-loop edges and ranking high-similarity edges, which costs $O(Md_x+M\log M)$, where $M=|\mathcal{E}|$ and $d_x$ is the input feature dimension. The MRQ graph is also built offline from expanded neighborhoods, with a construction cost of $O(N\bar{q}\log\bar{q})$, where $N=|\mathcal{V}|$ and $\bar{q}$ is the average number of candidate neighbors per node. Both auxiliary graphs are cached before training. During representation learning, the main cost is ChebNetII spectral propagation. A $K$-order ChebNetII encoder costs $O(KMd)$ per epoch on the original graph, where $d$ is the hidden dimension. The MRQ-based local summary computation adds $O(M_{\mathrm{MRQ}}d)$, and the debiased consistency loss adds $O(Nd)$. Thus, the representation learning complexity is $O(T_r(KMd+M_{\mathrm{MRQ}}d+Nd))$. In the anomaly scoring stage, the pretrained encoder is frozen, and the discrepancy-aware gating module processes the projected features, low-frequency representations, and cross-frequency discrepancy, costing $O(T_s(Nd_xd+Ndd_g+NdC))$, where $d_g$ is the gate hidden dimension and $C$ is the number of classes. Since $K$, $d$, $d_g$, and $C$ are small constants in practice, \ourmethod scales approximately linearly with graph size after preprocessing, with memory complexity $O(M+M_{\mathrm{MRQ}}+Nd+Nd_x)$.

\begin{table*}[t]
\centering

\begin{tabular}{l| r r r r r r}
\toprule
\textbf{Dataset} & \textbf{\# Nodes} & \textbf{\# Edges} & \textbf{\# Features} & \textbf{\# Anomaly}  & \textbf{\# Relation Concept}  & \textbf{\# Feature Type} \\
\midrule
Reddit & 10,984 & 168,016 & 64 & 3.3\% & Under Same Post & Text Embedding \\
Weibo & 8,405 & 407,963 & 400 & 10.3\% & Under Same Hashtag & Text Embedding \\
Amazon & 11,944 & 4,398,392 & 25 & 9.5\% & Review Correlation & Misc. Information \\
YelpChi & 45,954 & 3,846,979 & 32 & 14.5\% & Reviewer Interaction & Misc. Information \\
T-Finance & 39,357 & 21,222,543 & 10 & 4.6\% & Transaction Record & Misc. Information \\
Elliptic & 203,769 & 234,355 & 166 & 9.8\% & Payment Flow & Misc. Information \\
Tolokers & 11,758 & 519,000 & 10 & 21.8\% & Work Collaboration & Misc. Information \\
Questions & 48,921 & 153,540 & 301 & 3.0\% & Question Answering & Text Embedding \\
DGraph-Fin & 3,700,550 & 4,300,999 & 17 & 1.3\% & Loan Guarantor & Misc. Information \\
\bottomrule
\end{tabular}%
\caption{Data Set Statistics.}
\label{tab:4}
\end{table*}

\section{Detailed Experimental Setup}
\label{app:B}

\subsection{Datasets Details}
\label{app:B.1}
We used nine real-world datasets, and Table \ref{tab:4} provides statistical information on these datasets. Reddit, Weibo, and Questions focus on detecting anomalous accounts on social media platforms. Tolokers, Amazon, and YelpChi aim to identify fraudulent workers, reviews, and reviewers on crowdsourcing or e-commerce platforms. T-Finance, Elliptic, and DGraph-Fin are dedicated to detecting fraudulent users, illicit entities, and non-performing loans within financial networks.

\begin{itemize}
   \item Reddit \citep{c33}: This dataset contains a user-subreddit graph recording posts shared across multiple subreddits over the course of a month. The dataset includes verified banned user labels, focusing on the 1,000 most active subreddits and the 10,000 most active users, totaling 672,447 interactions. Posts are represented by feature vectors based on Linguistic Inquiry and Word Count (LIWC) categories.

   \item Weibo \citep{c33}: This dataset consists of a user tag graph from the Tencent Weibo platform, comprising 8,405 users and 61,964 tags. Suspicious activity is defined as posting two messages within a specific time period (e.g. 60 seconds). Users who engage in at least five such activities are flagged as suspicious, while others are classified as benign. The feature vectors are based on post location and bag-of-words features.

   \item Amazon \citep{c36}: This dataset focuses on identifying users who have paid to write fake reviews for products in the musical instruments category on Amazon.com. It includes three relationship types: U-P-U (users reviewing the same product), U-S-U (users giving the same star rating within a week), and U-V-U (users in the top 5\% for review similarity).

   \item YelpChi \citep{c35}: This dataset is designed to identify anomalous reviews on Yelp.com that unfairly promote or disparage products or businesses. It contains three types of edges: R-U-R (reviews by the same user), R-S-R (reviews of the same product with the same star rating), and R-T-R (reviews of the same product within the same month).

 \begin{table*}[t]
\centering

\setlength{\tabcolsep}{4pt}
\renewcommand{\arraystretch}{1.05}
\resizebox{\textwidth}{!}{%
\begin{tabular}{l|cccccccccc}
\toprule
\textbf{Model} & \textbf{Reddit} & \textbf{Weibo} & \textbf{Amazon} & \textbf{YelpChi} & \textbf{T-Finance} & \textbf{Elliptic} & \textbf{Tolokers} & \textbf{Questions} & \textbf{DGraph-Fin}  & \textbf{Avg. Rank} \\
\midrule
GCN       & 4.2$\pm$0.8 & 86.0$\pm$6.7 & 32.8$\pm$1.2 & 16.4$\pm$2.6 & 60.5$\pm$10.8 & 43.1$\pm$4.6 & 33.0$\pm$3.6 & 6.1$\pm$0.9 & 2.3$\pm$0.2 & 11.6 \\
GIN       & 4.3$\pm$0.6 & 67.6$\pm$7.4 & 75.4$\pm$4.3 & 23.7$\pm$5.4 & 44.8$\pm$7.1  & 40.1$\pm$3.2 & 31.8$\pm$3.2 & 6.7$\pm$1.1 & 2.0$\pm$0.1  & 12.1 \\
GAT       & 4.7$\pm$0.7 & 73.3$\pm$7.3 & \underline{81.6$\pm$1.7} & 25.0$\pm$2.9 & 28.9$\pm$8.6 & 44.2$\pm$6.6 & 33.0$\pm$2.0 & 7.3$\pm$1.2 & 2.2$\pm$0.2  & 7.4 \\
ACM       & 4.4$\pm$0.7 & 66.0$\pm$8.7 & 54.0$\pm$19.0 & 21.4$\pm$2.7 & 29.2$\pm$16.8 & \underline{63.1$\pm$4.8} & 34.4$\pm$3.5 & 7.2$\pm$1.9 & 2.2$\pm$0.4 & 10.0 \\
FAGCN     & 4.7$\pm$0.7 & 70.1$\pm$10.6 & 77.0$\pm$2.3 & 22.5$\pm$2.6 & 39.8$\pm$27.2 & 43.6$\pm$10.6 & 35.0$\pm$4.3 & 7.3$\pm$1.4 & 2.0$\pm$0.3 & 9.6 \\
AdaGNN    & \underline{4.9$\pm$0.8} & 28.3$\pm$2.8 & 75.7$\pm$6.3 & 22.7$\pm$2.1 & 23.3$\pm$7.6  & 39.2$\pm$7.9 & 32.2$\pm$3.9 & 5.3$\pm$0.9 & 2.1$\pm$0.3  & 12.6 \\
\midrule
GAS       & 4.7$\pm$0.7 & 65.7$\pm$8.4 & 80.5$\pm$1.7 & 21.7$\pm$3.3 & 45.7$\pm$13.4 & 46.0$\pm$4.9 & 31.7$\pm$3.0 & 6.3$\pm$2.0 & \underline{2.5$\pm$0.2} & 9.6 \\
DCI       & 4.3$\pm$0.4 & 76.2$\pm$4.3 & 72.5$\pm$7.9 & 24.0$\pm$4.8 & 51.0$\pm$7.2  & 43.4$\pm$4.9 & 32.1$\pm$4.2 & 6.1$\pm$1.3 & 2.0$\pm$0.2 & 11.5 \\
BWGNN     & 4.2$\pm$0.7 & 80.6$\pm$4.7 & 80.9$\pm$2.2 & 23.7$\pm$2.9 & 60.9$\pm$13.8 & 43.4$\pm$5.5 & 35.3$\pm$2.2 & 6.5$\pm$1.7 & 2.1$\pm$0.3  & 8.6 \\
GHRN      & 4.2$\pm$0.6 & 77.0$\pm$6.2 & 80.7$\pm$1.7 & 23.8$\pm$2.8 & 63.4$\pm$10.4 & 44.2$\pm$5.7 & 35.9$\pm$2.0 & 6.5$\pm$1.7 & 2.3$\pm$0.3  & 7.3 \\
ConsisGAD & 4.5$\pm$0.5 & 64.6$\pm$5.5 & 78.7$\pm$5.7 & 24.9$\pm$2.9 & 79.7$\pm$4.7  & 47.8$\pm$8.2 & 33.7$\pm$2.7 & \textbf{7.9$\pm$2.4} & 2.0$\pm$0.2  & 7.3 \\
APF & 4.2$\pm$0.7 & 83.1$\pm$5.6 & 78.2$\pm$5.5 & \underline{26.1$\pm$1.9} & 72.5$\pm$5.8  & 59.5$\pm$7.9 & \underline{37.3$\pm$2.1} & 5.6$\pm$0.8 & 2.2$\pm$0.2  & 6.9 \\
SpaceGNN  & 4.6$\pm$0.5 & 79.2$\pm$2.8 & 81.1$\pm$2.3 & 24.7$\pm$2.4 & \underline{80.0$\pm$3.5} & 44.1$\pm$3.5 & 33.8$\pm$2.5 & 7.4$\pm$1.6 & 2.0$\pm$0.3  & 6.5 \\
RHO       & 3.5$\pm$0.2 & \underline{89.2$\pm$0.3} & 62.0$\pm$0.1 & 16.1$\pm$0.4 & 32.2$\pm$0.2  & 26.6$\pm$0.7 & 21.2$\pm$0.3 & 4.3$\pm$0.1 & 0.5$\pm$0.1  & 14.8 \\
CARE-GNN  & 4.3$\pm$0.5 & 87.9$\pm$2.4 & 78.5$\pm$2.3 & 22.9$\pm$1.7 & 61.5$\pm$8.7  & 45.9$\pm$4.9 & 33.9$\pm$3.3 & 6.5$\pm$1.1 & 2.0$\pm$0.2 & 8.8 \\
PC-GNN    & 4.5$\pm$0.6 & 88.5$\pm$2.1 & 79.8$\pm$2.0 & 23.7$\pm$0.5 & 62.1$\pm$9.2  & 46.8$\pm$5.3 & 34.7$\pm$3.1 & 6.8$\pm$1.3 & 1.9$\pm$0.2  & 7.4 \\
\midrule

\textbf{\ourmethod} & \textbf{5.6$\pm$0.7} & \textbf{92.2$\pm$3.2} & \textbf{81.7$\pm$1.2} & \textbf{27.5$\pm$2.6} & \textbf{81.2$\pm$1.8} & \textbf{65.6$\pm$5.1} & \textbf{38.8$\pm$2.9} & \underline{7.5$\pm$2.0} & \textbf{2.8$\pm$0.2} & \textbf{1.1} \\
\bottomrule
\end{tabular}%
}
\caption{Comparison of AUPRC (\%) across models. The best and second-best models are highlighted in \textbf{bold} and \underline{underlined}.}
\label{tab:5}
\end{table*}

   \item T-Finance \citep{tang2022rethinking}: This dataset is designed to detect anomalous accounts within a transaction network. Nodes represent unique anonymous accounts, characterized by 10 features relating to registration date, login activity and interaction frequency. Edges denote transactions between accounts, and anomalies are annotated by human experts according to categories such as fraud, money laundering and online gambling.

  \item Elliptic \citep{weber2019anti}: This dataset contains over 200,000 Bitcoin transactions (nodes), 234,000 directed payment flows (edges) and 166 node features. It maps Bitcoin transactions to real-world entities, categorizing them as legitimate (such as exchanges, wallet providers and miners) or illicit (such as scams, malware, terrorist organizations, ransomware and Ponzi schemes).

  \item Tolokers \citep{c34}: This dataset originates from the Toloka crowdsourcing platform. Nodes represent workers who have participated in at least one of 13 projects. If two workers collaborate on the same task, they are connected by an edge. The objective is to predict which workers will be banned from the project. Node features are based on worker profiles and task performance.

  \item Questions \citep{c34}: This dataset originates from the Yandex Q\&A platform. Users are represented as nodes, and edges denote answers exchanged between users over a one-year period (September 2021 to August 2022). The focus is on users interested in medical topics. The task is to predict which users will remain active by the end of this period. Node features include the average FastText embeddings of words in user descriptions; a binary feature is used to indicate users with no description.

  \item DGraph-Fin \citep{huang2022dgraph}: This dataset is a large-scale dynamic financial social network provided by FinVolution Group. Nodes represent users, while edges denote emergency contact relationships. Anomalous nodes correspond to fraudulent users identified based on their loan repayment behavior. The dataset contains approximately 3.7 million nodes and 4.3 million dynamic edges, with over 1.2 million ground-truth labeled nodes and a highly imbalanced anomaly ratio of approximately 1.3\% among the labeled nodes.
\end{itemize}

\begin{table}[t]
  \centering
  
  \setlength{\tabcolsep}{3pt}
  \resizebox{\columnwidth}{!}{%
  \begin{tabular}{cccccc}
    \toprule
    \textbf{Dataset} & \textbf{Model} & \textbf{Metric} & \textbf{T-Value} & \textbf{P-Value} & \textbf{Significance} \\
    \midrule
    Reddit     & SpaceGNN      & AUROC & 8.0717  & 0.0013 & Significant \\
    Weibo      & APF      & AUROC & 7.1132  & 0.0021 & Significant \\
    Amazon     & BWGNN     & AUROC & 0.2472  & 0.8169 & Not Significant \\
    T-Finance  & SpaceGNN  & AUROC & 3.9131 & 0.0173 & Significant \\
    Tolokers   & APF      & AUROC & 0.3521  & 0.7425	 & Not Significant \\
    YelpChi    & APF & AUROC & 0.1385	  & 0.8965 & Not Significant \\
    \bottomrule
  \end{tabular}%
  }
  \caption{Summary of the results of paired t-tests comparing the AUROC of \ourmethod and sub-optimal models on six datasets across five different random seeds for anomaly detection tasks.}
  \label{tab:6}
\end{table}

\begin{figure*}[t]
    \centering
    \begin{subfigure}[b]{0.24\textwidth}
        \centering
        \includegraphics[width=\textwidth]{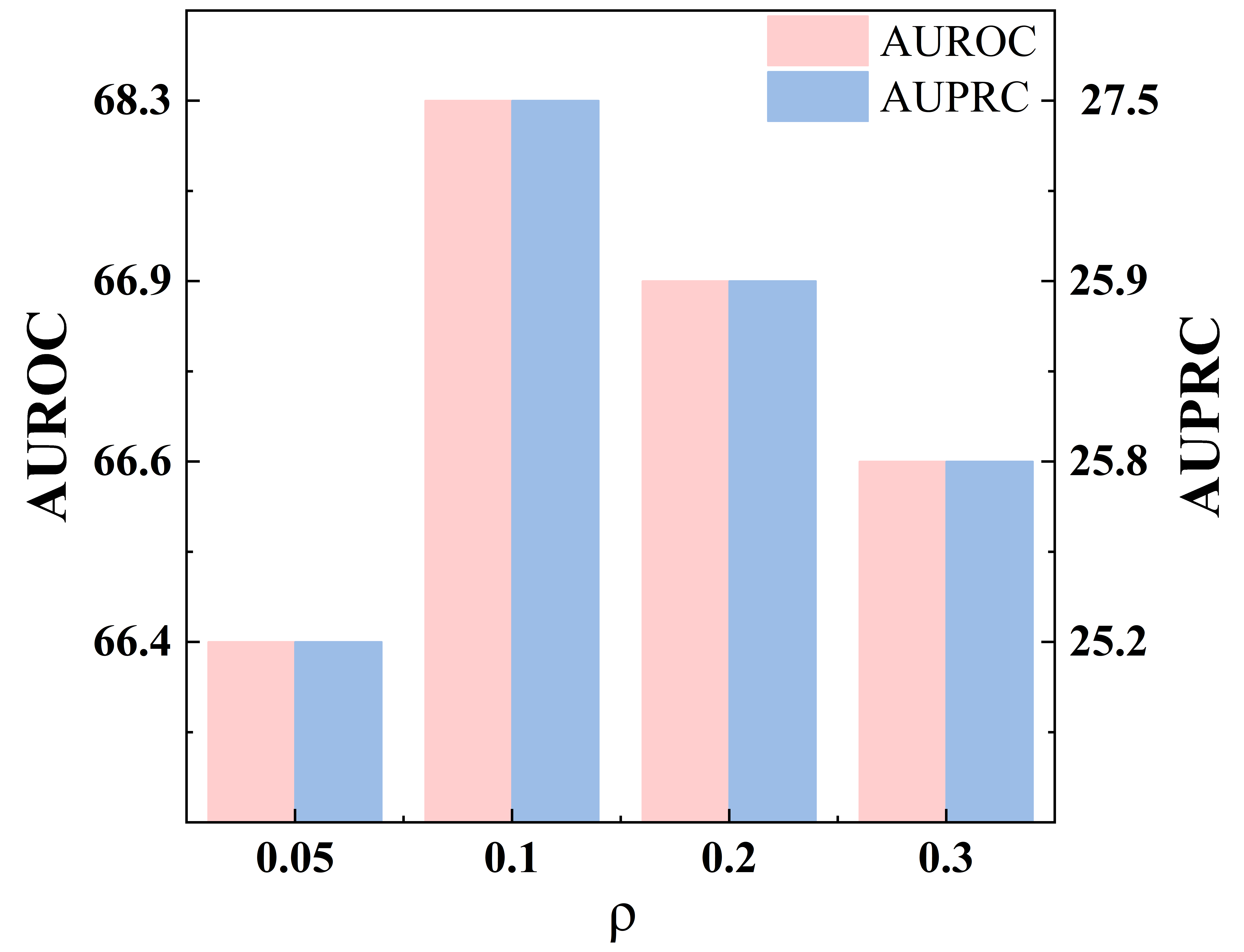}
        \caption{YelpChi}
        \label{fig:rho_yelpchi_app}
    \end{subfigure}
    \hfill
    \begin{subfigure}[b]{0.24\textwidth}
        \centering
        \includegraphics[width=\textwidth]{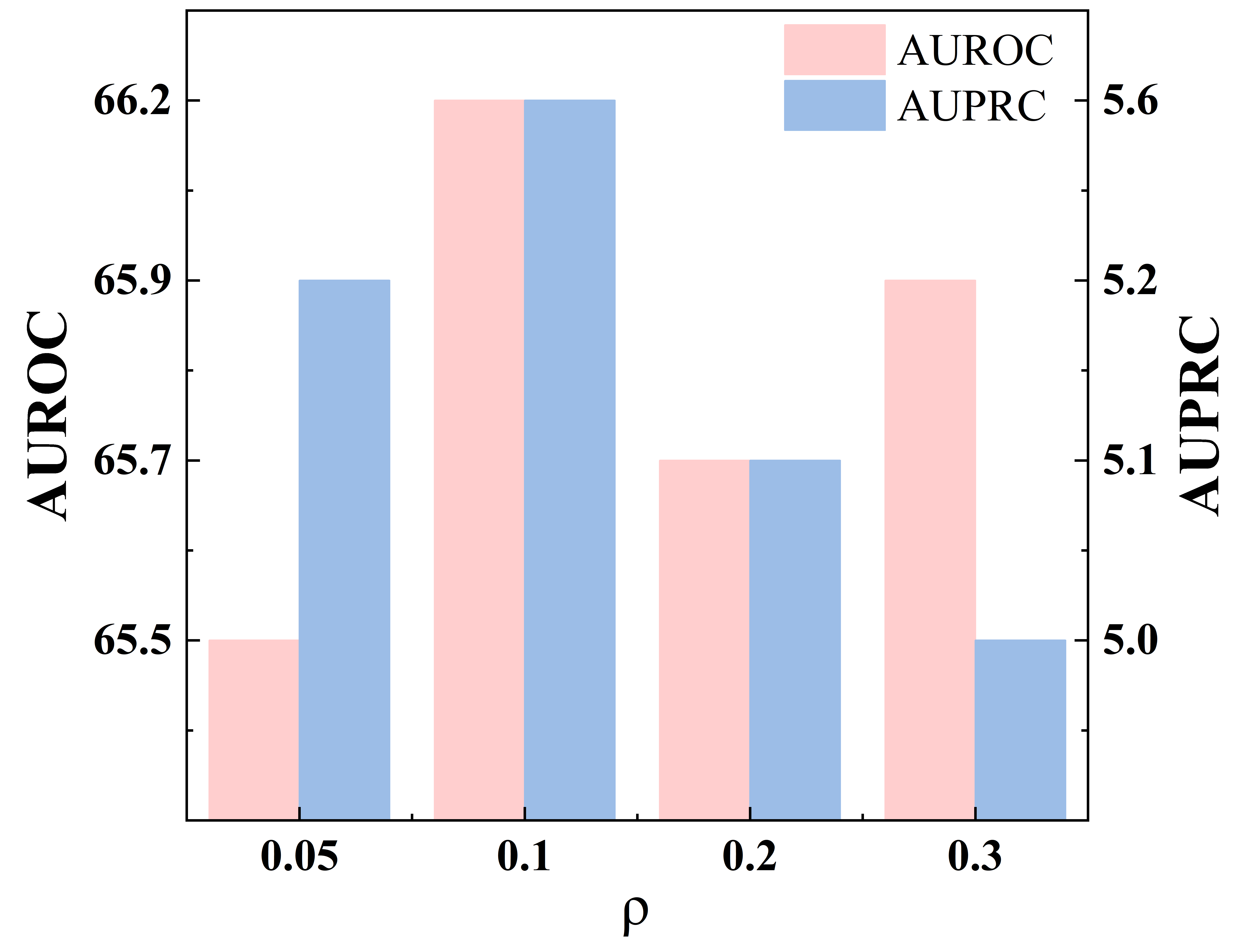}
        \caption{Reddit}
        \label{fig:rho_reddit_app}
    \end{subfigure}
    \hfill
    \begin{subfigure}[b]{0.24\textwidth}
        \centering
        \includegraphics[width=\textwidth]{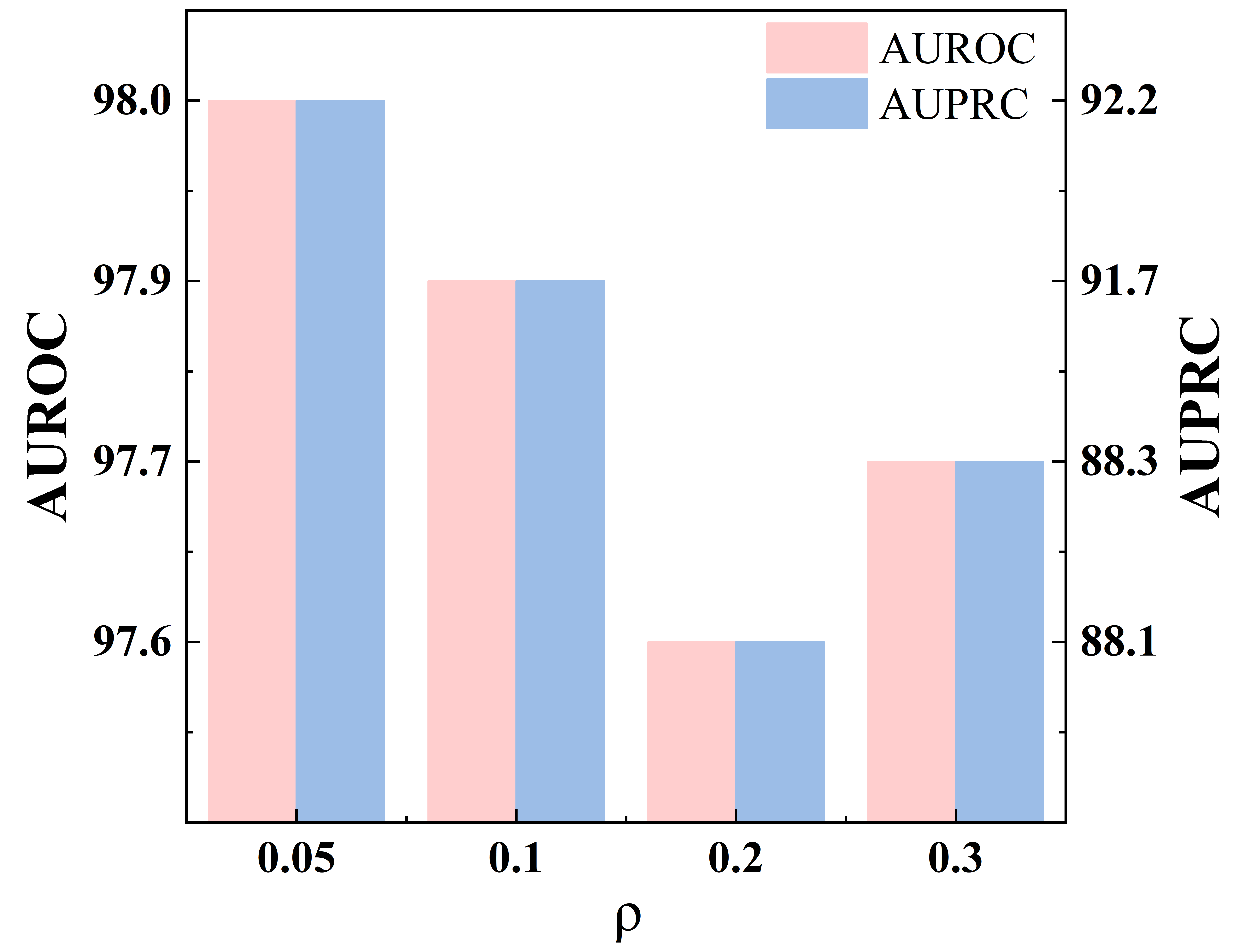}
        \caption{Weibo}
        \label{fig:rho_weibo_app}
    \end{subfigure}
    \hfill
    \begin{subfigure}[b]{0.24\textwidth}
        \centering
        \includegraphics[width=\textwidth]{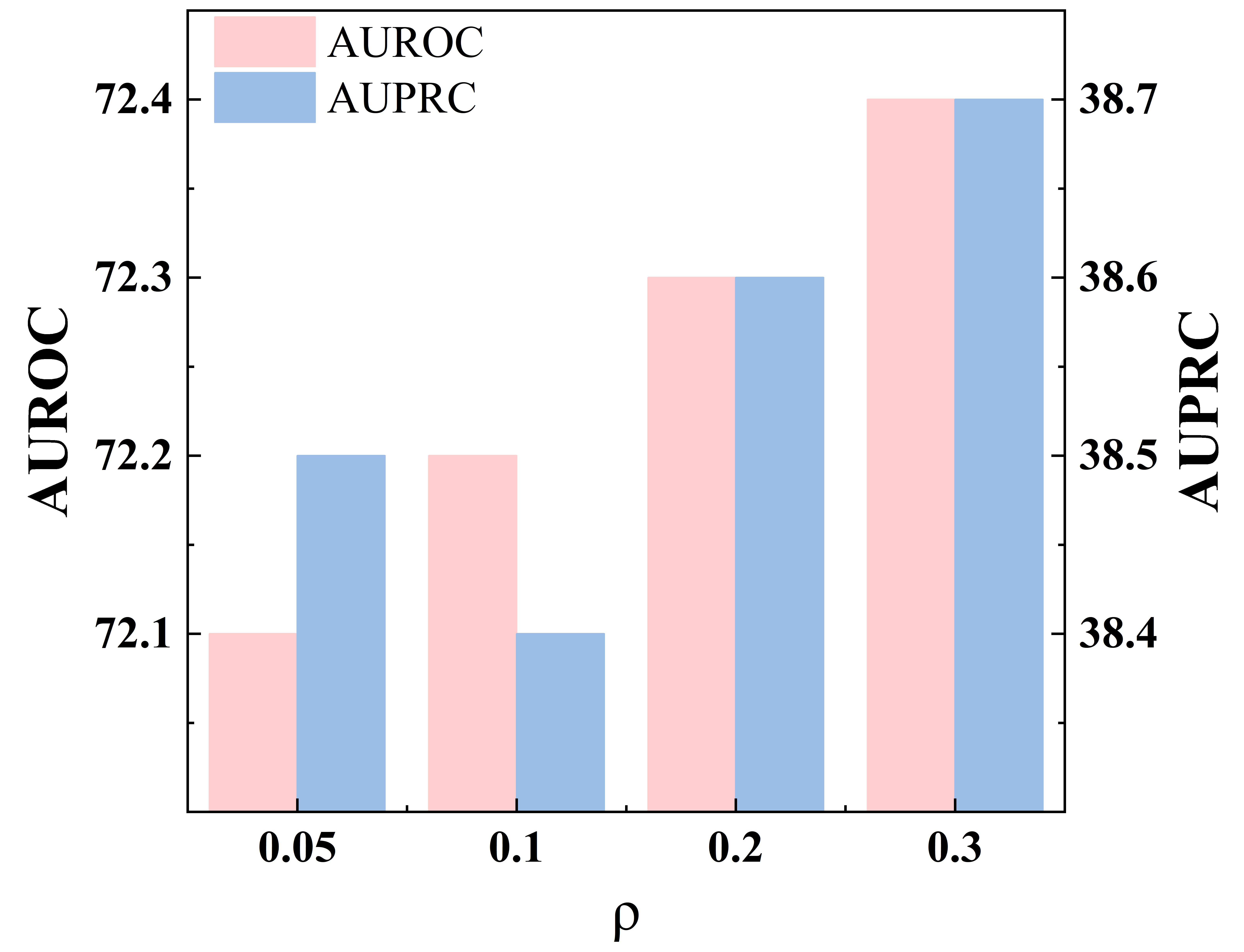}
        \caption{Tolokers}
        \label{fig:rho_tolokers_app}
    \end{subfigure}
    \caption{Additional results of the intervention ratio $\rho$ on YelpChi, Reddit, Weibo, and Tolokers.}
    \label{fig:rho_appendix}
\end{figure*}

\begin{figure*}[t]
    \centering
    \begin{subfigure}[b]{0.24\textwidth}
        \centering
        \includegraphics[width=\textwidth]{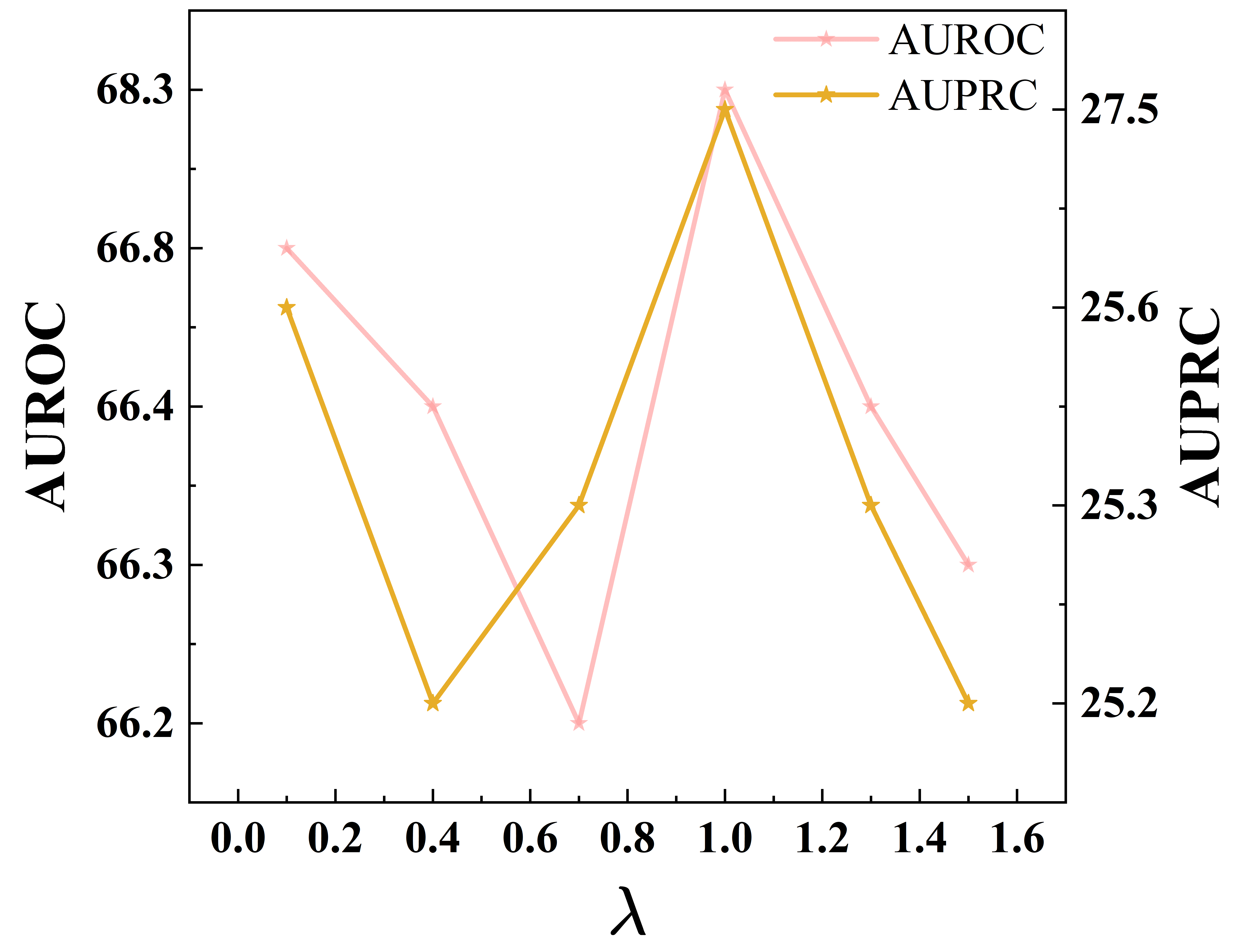}
        \caption{YelpChi}
        \label{fig:lambda_yelpchi_app}
    \end{subfigure}
    \hfill
    \begin{subfigure}[b]{0.24\textwidth}
        \centering
        \includegraphics[width=\textwidth]{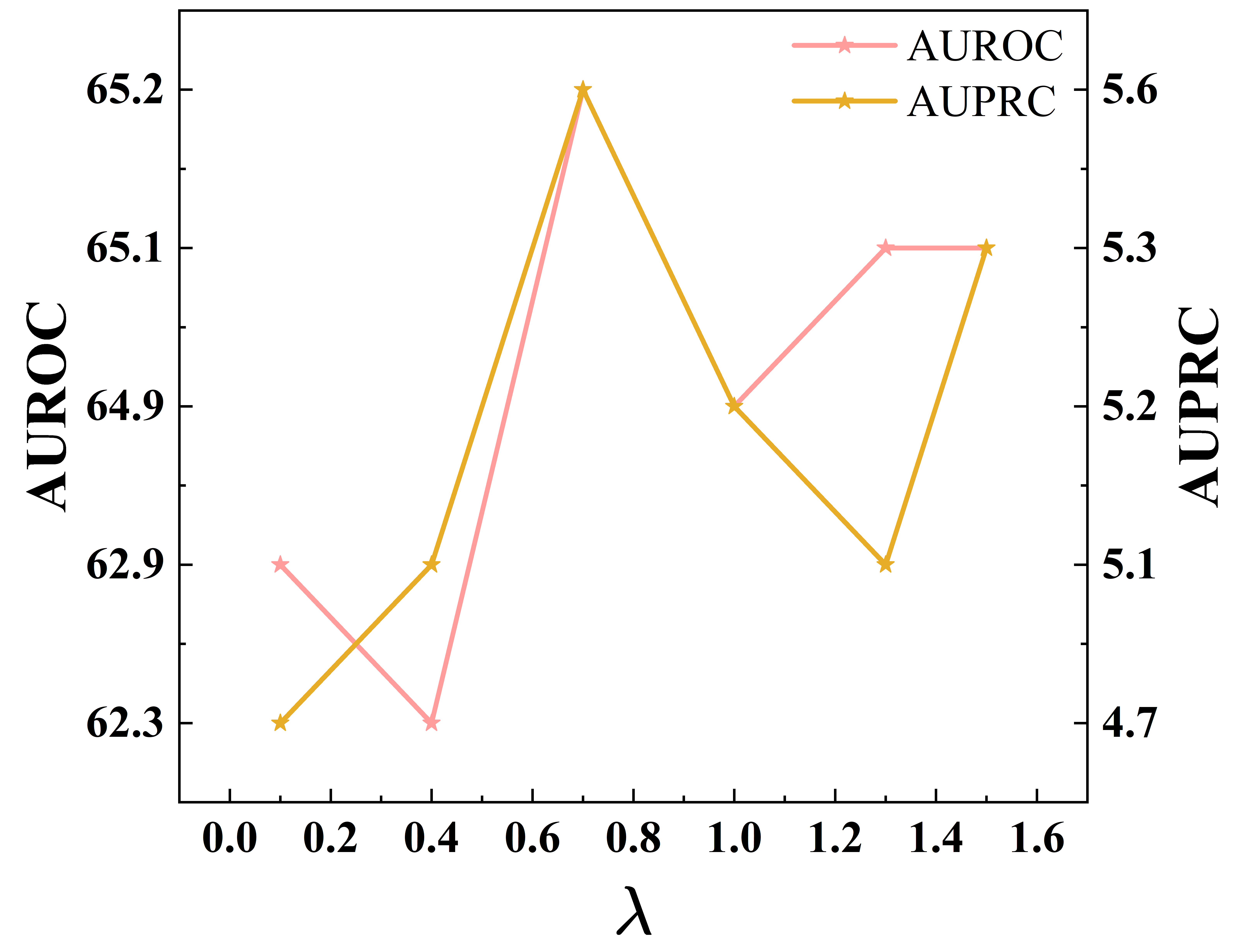}
        \caption{Reddit}
        \label{fig:lambda_reddit_app}
    \end{subfigure}
    \hfill
    \begin{subfigure}[b]{0.24\textwidth}
        \centering
        \includegraphics[width=\textwidth]{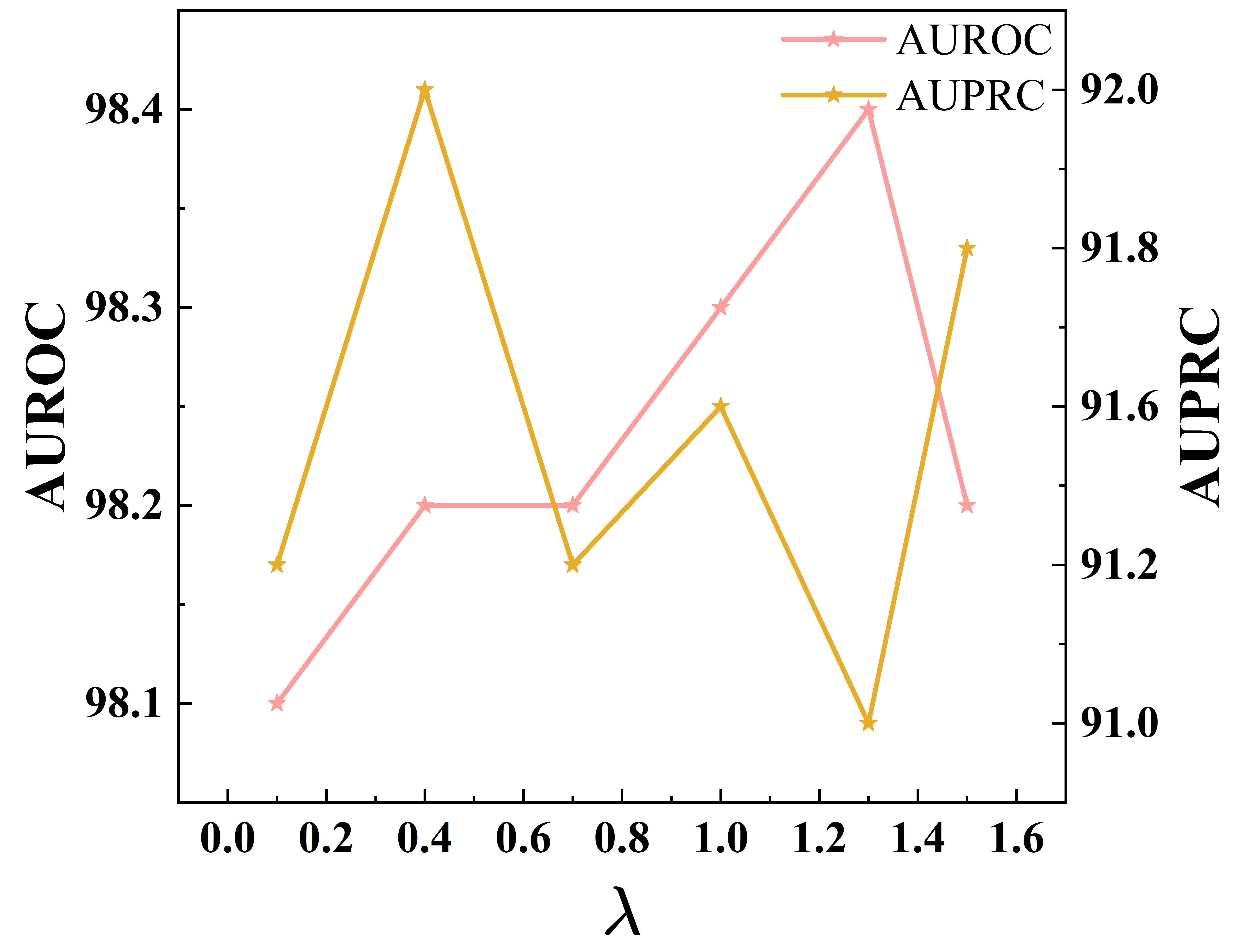}
        \caption{Weibo}
        \label{fig:lambda_weibo_app}
    \end{subfigure}
    \hfill
    \begin{subfigure}[b]{0.24\textwidth}
        \centering
        \includegraphics[width=\textwidth]{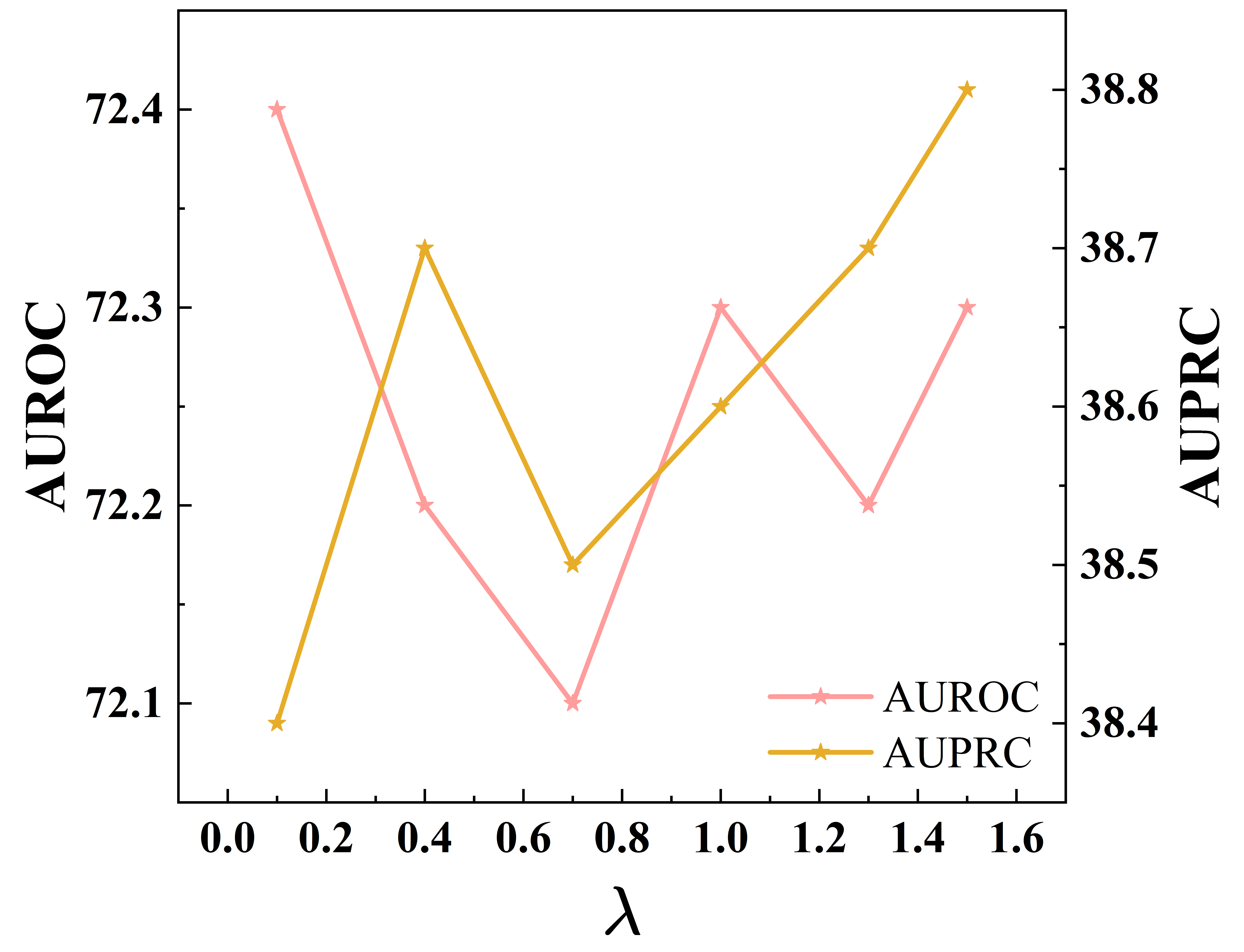}
        \caption{Tolokers}
        \label{fig:lambda_tolokers_app}
    \end{subfigure}
    \caption{Additional results of the dual-view consistency weight $\lambda$ on YelpChi, Reddit, Weibo, and Tolokers.}
    \label{fig:lambda_appendix}
\end{figure*}

\begin{figure*}[t]
    \centering
    \newcommand{\figheight}{3.4cm}

    \begin{subfigure}[b]{0.24\textwidth}
        \centering
        \includegraphics[height=\figheight]{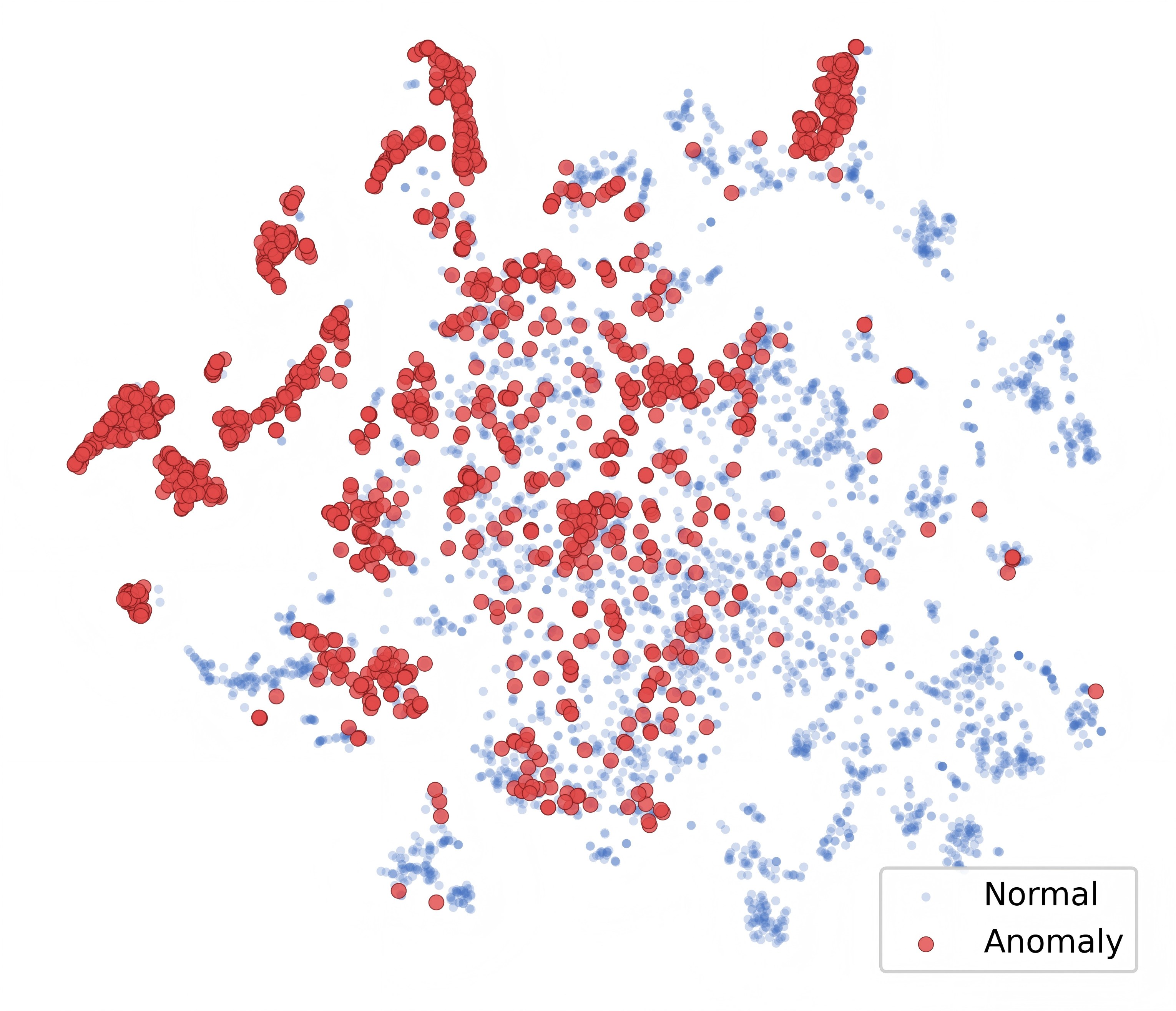}
        \caption{Elliptic}
        \label{fig:tsne_elliptic}
    \end{subfigure}
    \hfill
    \begin{subfigure}[b]{0.24\textwidth}
        \centering
        \includegraphics[height=\figheight]{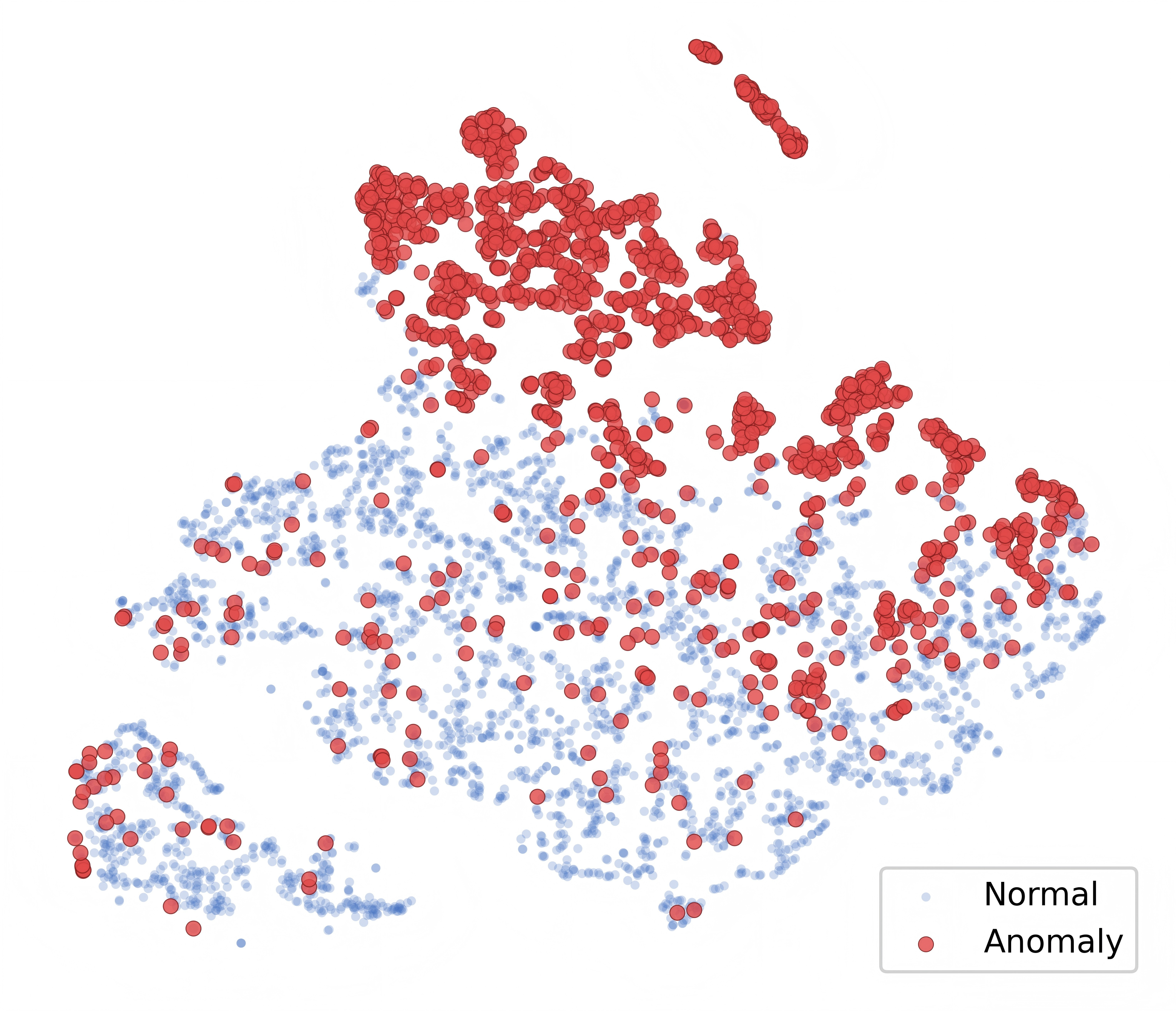}
        \caption{T-Finance}
        \label{fig:tsne_tfinance}
    \end{subfigure}
    \hfill
    \begin{subfigure}[b]{0.24\textwidth}
        \centering
        \includegraphics[height=\figheight]{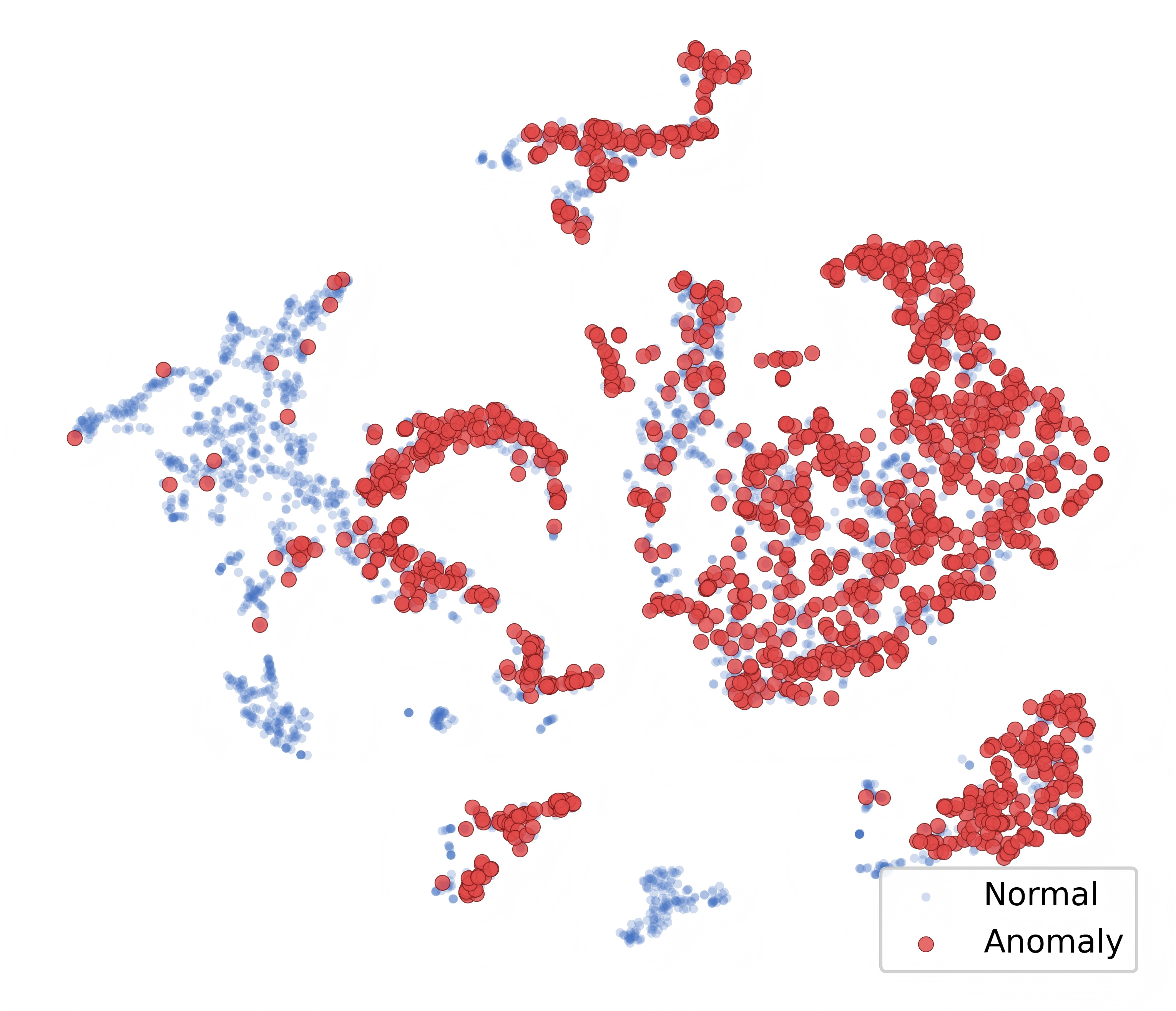}
        \caption{Tolokers}
        \label{fig:tsne_tolokers}
    \end{subfigure}
    \hfill
    \begin{subfigure}[b]{0.24\textwidth}
        \centering
        \includegraphics[height=\figheight]{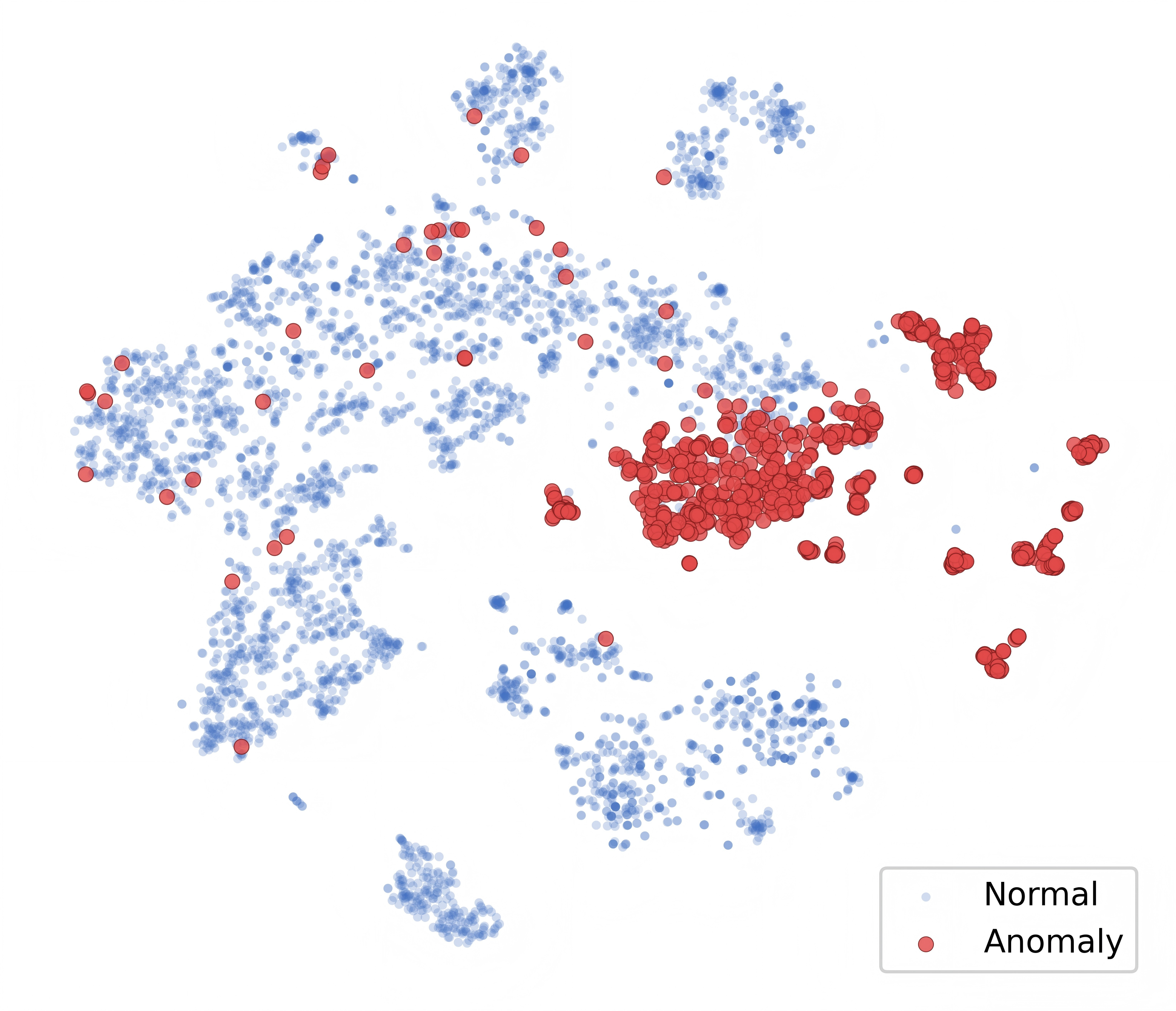}
        \caption{Weibo}
        \label{fig:tsne_weibo}
    \end{subfigure}

    \caption{The t-SNE visualization of discrepancy-aware node representations on Elliptic, T-Finance, Tolokers, and Weibo. Red points indicate anomalies, while blue points represent normal nodes.}
    \label{fig:tsne_visualization}
\end{figure*}

\begin{table}[t]
  \centering
  
  \setlength{\tabcolsep}{3pt}
  \resizebox{\columnwidth}{!}{%
  \begin{tabular}{cccccc}
    \toprule
    \textbf{Dataset} & \textbf{Model} & \textbf{Metric} & \textbf{T-Value} & \textbf{P-Value} & \textbf{Significance} \\
    \midrule
    Reddit     & AdaGNN       & AUPRC & 3.1873  & 0.0333 & Significant \\
    Weibo      & RHO       & AUPRC & 2.2140 & 0.0912 & Not Significant \\
    Amazon     & GAT  & AUPRC & 0.4362 & 0.6852 & Not Significant \\
    T-Finance  & SpaceGNN  & AUPRC & 1.2500  & 0.2794 & Not Significant \\
    Tolokers   & APF       & AUPRC & 4.1926  & 0.0138 & Significant \\
    YelpChi    & APF & AUPRC & 4.4620  & 0.0111 &  Significant \\
    \bottomrule
  \end{tabular}%
  }
  \caption{Summary of the paired t-test results comparing the AUPRC of \ourmethod and sub-optimal models across six datasets under five different random seeds for the anomaly detection task.}
  \label{tab:7}
\end{table}

\subsection{Evaluation and Implementation Details}
\label{app:B.2}

We implement \ourmethod with PyTorch and DGL. All experiments are conducted on a server with a single NVIDIA GeForce RTX 4090 GPU with 24 GB of memory. 

\ourmethod is optimized in two stages. In the representation learning stage, we use Adam to optimize the encoder with a learning rate of $1\times10^{-3}$. The ChebNetII polynomial order $K$ and the hidden dimension are specified by the training configuration and selected according to validation performance. To enforce monotonicity at the interpolation nodes, we parameterize the interpolation responses using ReLU-constrained nonnegative increments combined with cumulative subtraction for decreasing (low-frequency) responses and cumulative addition for increasing (high-frequency) responses, followed by Chebyshev interpolation to obtain the polynomial coefficients. For each node, while the MRQ objective theoretically supports arbitrary $k$-hop neighborhoods, in our implementation we set $k=1$ (i.e., the one-hop expanded neighborhood) to balance local contrastive effectiveness and computational efficiency. The MRQ graph is constructed by retaining the central node and greedily selecting one-hop candidates that improve the Rayleigh-quotient-based objective; the selection stops once no further improvement is possible without using a fixed top-$k$ budget, and the resulting sampled graph is cached after pre-computation to avoid repeated sampling. To generate the camouflage-suppressed view, we remove a proportion $\rho$ of non-self-loop edges with the highest feature similarity, where $\rho$ is selected from $\{0.05, 0.1, 0.2, 0.3\}$ based on validation performance. The counterfactual consistency weight $\lambda$ is selected from $\{0.1, 0.4, 0.7, 1.0, 1.3, 1.5\}$ based on validation performance. In the anomaly scoring stage, we freeze the pretrained encoder and train the downstream scoring module with Adam. For gate regularization, we fix $\beta = 1.0$ and $(p^a, p^n) = (0, 1)$. The model is evaluated every 5 epochs when the fine-tuning epoch number is no larger than 500, and otherwise every 20 epochs. We select the checkpoint with the best validation AUROC and report the corresponding test performance. For all baselines, we follow the official GADBench protocol and use the recommended hyperparameter settings.

\section{More Experimental Results}
\label{app:c}

\subsection{Comparison Results in AUPRC}\label{app:main_result}
We report the experimental results of AUPRC  for our proposed method compared to state-of-the-art (SOTA) graph neural network-based approaches in Table \ref{tab:5}.

The AUPRC results further verify the effectiveness of \ourmethod under class-imbalanced anomaly detection scenarios. Compared with AUROC, AUPRC is more sensitive to the ranking quality of anomalous nodes, especially when anomalies account for only a small proportion of all nodes. As shown in Table \ref{tab:5}, \ourmethod achieves the best overall average rank and obtains the best AUPRC on most datasets, demonstrating its strong ability to identify rare anomalous nodes.

The improvements are particularly clear on camouflage-prone datasets such as Weibo, YelpChi, T-Finance, Elliptic, and Tolokers. This indicates that the proposed spatial-spectral debiased representation learning can reduce the misleading effect of high-similarity camouflage connections, while the discrepancy-aware gated scoring module further improves the ranking of anomalous nodes by preserving cross-frequency differences. On highly imbalanced datasets such as Reddit and DGraph-Fin, although the absolute AUPRC values are relatively small due to the limited number of anomalies, \ourmethod still achieves consistent improvements over competing methods, suggesting that it remains effective under severe label imbalance.

Overall, the AUPRC results complement the AUROC comparison by showing that \ourmethod not only improves global discrimination ability, but also provides more reliable anomaly ranking performance. These observations further support the effectiveness of combining structural debiasing, dual-frequency representation learning, and discrepancy-aware gated scoring for camouflage-aware graph anomaly detection.    

\subsection{Additional Ablation Study}\label{app:abl}

Additional ablation results on six representative datasets are presented in Table~\ref{tab:ablation_full}.

\begin{table*}[t]
\centering
\resizebox{\textwidth}{!}{%
\begin{tabular}{l|cc cc cc cc cc cc}
\toprule
\textbf{Variant} &
\multicolumn{2}{c}{\textbf{Reddit}} &
\multicolumn{2}{c}{\textbf{Weibo}} &
\multicolumn{2}{c}{\textbf{Amazon}} &
\multicolumn{2}{c}{\textbf{YelpChi}} &
\multicolumn{2}{c}{\textbf{Elliptic}} &
\multicolumn{2}{c}{\textbf{DGraph-Fin}} \\
\cmidrule(lr){2-3}
\cmidrule(lr){4-5}
\cmidrule(lr){6-7}
\cmidrule(lr){8-9}
\cmidrule(lr){10-11}
\cmidrule(lr){12-13}
&
\textbf{AUPRC} & \textbf{AUROC} &
\textbf{AUPRC} & \textbf{AUROC} &
\textbf{AUPRC} & \textbf{AUROC} &
\textbf{AUPRC} & \textbf{AUROC} &
\textbf{AUPRC} & \textbf{AUROC} &
\textbf{AUPRC} & \textbf{AUROC} \\
\midrule
\ourmethod &
\textbf{5.6$\pm$0.7} & \textbf{66.2$\pm$2.5} &
\textbf{92.2$\pm$3.2} & \textbf{98.0$\pm$0.8} &
\textbf{81.7$\pm$1.2} & \textbf{91.9$\pm$1.2} &
\textbf{27.5$\pm$2.6} & \textbf{68.3$\pm$3.2} &
\textbf{65.6$\pm$5.1} & \textbf{89.7$\pm$1.1} &
\textbf{2.8$\pm$0.2} & \textbf{68.4$\pm$0.8} \\
\midrule
w/o $\mathcal{L}_c$ &
4.5$\pm$0.6 & 61.3$\pm$2.5 &
91.3$\pm$2.0 & 97.0$\pm$0.6 &
56.1$\pm$4.2 & 90.3$\pm$0.8 &
24.6$\pm$3.4 & 66.8$\pm$3.3 &
58.6$\pm$7.0 & 87.4$\pm$1.3 &
1.8$\pm$0.5 & 63.2$\pm$0.5 \\

w/o $\mathbf{Z}_H$ &
4.3$\pm$0.5 & 61.6$\pm$3.2 &
84.9$\pm$13.5 & 97.0$\pm$1.3 &
57.8$\pm$6.1 & 90.8$\pm$0.9 &
25.1$\pm$4.1 & 67.1$\pm$3.6 &
57.3$\pm$10.6 & 87.1$\pm$1.8 &
1.6$\pm$0.1 & 58.5$\pm$0.1 \\

w/o $\mathbf{Z}_L$ &
3.9$\pm$0.3 & 60.3$\pm$2.6 &
91.8$\pm$1.7 & 97.2$\pm$0.2 &
78.7$\pm$2.5 & 89.9$\pm$1.5 &
22.9$\pm$2.8 & 62.7$\pm$3.9 &
31.0$\pm$8.9 & 77.6$\pm$2.3 &
2.1$\pm$0.2 & 67.4$\pm$0.1 \\

w/o GF &
5.2$\pm$0.6 & 62.8$\pm$2.6 &
89.9$\pm$2.2 & 97.7$\pm$0.3 &
79.2$\pm$2.2 & 90.7$\pm$1.8 &
22.8$\pm$2.2 & 63.7$\pm$3.6 &
63.3$\pm$5.9 & 87.9$\pm$2.2 &
1.8$\pm$0.2 & 65.1$\pm$0.7 \\

w/o $\mathbf{Z}_d$ &
5.1$\pm$0.5 & 65.3$\pm$2.8 &
91.8$\pm$2.0 & 97.2$\pm$0.5 &
76.1$\pm$4.2 & 91.0$\pm$1.7 &
26.2$\pm$2.2 & 64.4$\pm$3.5 &
57.3$\pm$4.4 & 89.2$\pm$1.1 &
2.1$\pm$0.3 & 65.6$\pm$2.4 \\

w/o $\mathbf{L}_{reg}$ &
5.0$\pm$0.7 & 64.5$\pm$2.4 &
92.0$\pm$1.7 & 97.6$\pm$0.6 &
71.9$\pm$5.6 & 90.3$\pm$3.1 &
26.6$\pm$2.7 & 64.8$\pm$3.0 &
56.4$\pm$7.4 & 89.1$\pm$1.3 &
2.0$\pm$0.1 & 67.0$\pm$1.0 \\

\bottomrule
\end{tabular}%
}
\caption{Ablation study on representative datasets.}
\label{tab:ablation_full}
\end{table*}

These ablation results provide a more comprehensive view of how different components contribute to \ourmethod  across diverse datasets. Although the magnitude of performance degradation varies across datasets, removing any key component generally weakens the model, indicating that the proposed modules play complementary roles rather than contributing independently. In particular, the variants without the low- or high-frequency branch show that relying on a single frequency view is insufficient for camouflage-aware anomaly detection. The low-frequency branch helps capture stable community-level semantics, while the high-frequency branch preserves local discrepancy signals that are more sensitive to camouflaged anomalies.

Another observation is that the performance drop caused by removing the debiased consistency loss is more evident on datasets where misleading neighborhood information can strongly affect message passing. This suggests that aligning the original graph view with the camouflage-suppressed view helps the encoder reduce its dependence on high-similarity camouflage connections. Meanwhile, the variant without gated fusion also suffers from consistent degradation, showing that simply combining dual-frequency representations cannot fully exploit their discrepancy. By contrast, the proposed frequency-gated scoring module adaptively balances semantic consistency and local heterogeneity, leading to more reliable anomaly scores.

Furthermore, removing the cross-frequency discrepancy representation $\mathbf{Z}_d$ leads to performance degradation, indicating that explicit discrepancy modeling provides valuable complementary evidence for adaptive frequency fusion. Removing the gate regularization loss $\mathcal{L}_{reg}$ also reduces performance, demonstrating the benefits of class-aware guidance in balancing low- and high-frequency information. These results further support the effectiveness of discrepancy-aware frequency-gated anomaly scoring.

Overall, the additional ablation study further confirms that \ourmethod  benefits from the cooperation of spatial debiasing, dual-frequency representation learning, and discrepancy-aware scoring. These results support the design choice of using a two-stage framework, where the first stage learns camouflage-resistant representations and the second stage converts cross-frequency evidence into discriminative anomaly predictions.

\subsection{Additional Visualization}\label{app:Visualization}

To further validate the discriminative capability of the cross-frequency discrepancy signal, we provide additional t-SNE visualizations on Elliptic, T-Finance, Tolokers, and Weibo in Figure \ref{fig:tsne_visualization}.  Across these datasets, anomalous nodes tend to form distinguishable local clusters or occupy relatively separated regions from most normal nodes, while normal nodes are generally more broadly distributed. 

These observations further support our motivation that camouflaged anomalies can be characterized by the mismatch between low-frequency community semantics and high-frequency local heterogeneity. By explicitly encoding such cross-frequency discrepancy, \ourmethod can produce more anomaly-sensitive representations and provide more reliable evidence for the frequency-gated anomaly scoring module.

\subsection{Additional Parameter Study}\label{app:param}

To further verify the robustness of \ourmethod to hyperparameter settings, we provide additional parameter sensitivity results on YelpChi, Reddit, Weibo, and Tolokers. The results are shown in Figures \ref{fig:rho_appendix} and \ref{fig:lambda_appendix}.

For the intervention ratio $\rho$, the results on the additional datasets are generally consistent with the observations in the main paper. A very small $\rho$ cannot sufficiently suppress camouflage-induced structural bias, whereas an overly large $\rho$ may remove useful topology and lead to performance degradation. In most cases, \ourmethod achieves stable and competitive performance when $\rho$ is set to a moderate value, suggesting that the proposed camouflage-suppressed graph benefits from a balanced structural intervention strategy.

For the dual-view consistency weight $\lambda$, the results also show a similar trend. A weak consistency constraint limits the debiasing effect across factual and counterfactual views, while an excessively strong constraint may over-regularize the representation learning process. The best or near-best results are usually obtained with a moderate $\lambda$, which further confirms that the dual-view consistency objective should be properly balanced with the contrastive learning objective.

\subsection{Statistical Analysis and Validation}\label{app:sig}

To reduce the influence of randomness, we further conduct two-sided paired t-tests between \ourmethod and the corresponding sub-optimal baseline under five random seeds. For each dataset and metric, the results of the two models obtained with the same seed are paired, and the paired difference is defined as the score of \ourmethod minus that of the baseline. Thus, a positive (T)-value indicates that \ourmethod performs better. The null hypothesis assumes that the expected paired difference is zero, and the significance level is set to $\alpha=0.05$. Tables \ref{tab:6} and \ref{tab:7} report the statistical test results for AUROC and AUPRC, respectively. For both AUROC and AUPRC, \ourmethod achieves statistically significant improvements over the strongest competing baselines on three of the six selected datasets, while maintaining higher mean performance across all six datasets. These results suggest that the performance gains of \ourmethod are stable across different random seeds and provide further evidence for the effectiveness of the proposed spatial-spectral debiased representation learning and discrepancy-aware frequency-gated anomaly scoring modules.

\end{document}